\documentclass[11pt]{article}

\PassOptionsToPackage{table}{xcolor}
\usepackage[preprint]{acl}
\usepackage{times}
\usepackage{latexsym}
\usepackage[T1]{fontenc}
\usepackage[utf8]{inputenc}
\usepackage{microtype}
\usepackage{inconsolata}
\usepackage{graphicx}
\usepackage{amsmath}
\usepackage{amssymb}
\usepackage{booktabs}
\usepackage{multirow}
\usepackage{array}
\usepackage{xcolor}
\usepackage{enumitem}
\usepackage{algorithm}
\usepackage{algpseudocode}
\usepackage{tcolorbox}
\definecolor{promptblue}{HTML}{0A2F99}

\newcommand{\vs}{\emph{vs.}}
\newcommand{\mask}{\texttt{[MASK]}}
\newcommand{\vpmi}{\Delta}
\newcommand{\vpo}{\textsc{VPO}}
\newcommand{\what}{\textsc{What}}
\newcommand{\anti}{\textsc{Anti}}

\title{The Confidence Trap in Diffusion MLLMs:\\How Unmasking Order Shapes Visual Hallucination}

\author{
  Yuxuan Fu\textsuperscript{*,1},
  Ruiqing Wang\textsuperscript{*,1},
  Xiaoyu Tan\textsuperscript{*,2},
  Teqi Hao\textsuperscript{*,3},
  Shaojie Shi\textsuperscript{3},
  Xihe Qiu\textsuperscript{\textdagger,1} \\
  \normalfont\small
  \textsuperscript{1}Shanghai University of Engineering Science \quad
  \textsuperscript{2}National University of Singapore \\
  \normalfont\small
  \textsuperscript{3}Artificial Intelligence Innovation and Incubation (AI\textsuperscript{3}) Institute, Fudan University \\
  {\tt\footnotesize yuxuanfu@sues.edu.cn, ruiqingwang@sues.edu.cn, txywilliam1993@outlook.com} \\[-1pt]
  {\tt\footnotesize 2362769286@qq.com, sjshi24@m.fudan.edu.cn, qiuxihe1993@gmail.com} \\
  {\normalfont\small Code: \url{https://github.com/yuxuanfuego/VPO}}
}

\begin{document}
\maketitle
\begingroup\NoHyper\renewcommand\thefootnote{}\footnotetext{\textsuperscript{*}Equal contribution.\quad \textsuperscript{\textdagger}Corresponding author.}\endNoHyper\endgroup

\begin{abstract}
Diffusion Multimodal Large Language Models (dMLLMs) break left-to-right decoding by unmasking tokens in arbitrary order, typically guided by model confidence.
Intuitively, unmasking high-confidence tokens first should anchor reliable visual facts.
Across three heterogeneous dMLLMs (LLaDA-V, Dream-VL, and MMaDA), however, we identify a \emph{Confidence Trap}: local confidence is misaligned with visual faithfulness because it conflates linguistic predictability with image-specific support.
Under confidence ordering, late object hallucination rates reach $15\times$--$23\times$ early levels as Visual Pointwise Mutual Information (Visual-PMI) decays, and local confidence separates grounded objects from hallucinations far worse than Visual-PMI or unmasking progress.
To resolve this mismatch directly, we separate \emph{what} to predict from \emph{when} to commit it: \textbf{Visual-PMI Ordering (\vpo{})} keeps argmax tokens fixed with $0\%$ flips and aligns unmasking priority with Visual-PMI via a lightweight drop-image contrast.
\vpo{} commits matched ground-truth objects earlier on LLaDA-V and Dream-VL, lowers Dream-VL hallucinations while lifting recall, leads LLaDA-V CHAIR-500 at $71.59$ F1, boosts AMBER-Relation by $+6.7\%$, and composes with VRCD for top Dream-VL F1, while mapping its neutral boundaries.

\end{abstract}

\section{Introduction}
\label{sec:intro}

Recent research has seen a surge in Diffusion Multimodal Large Language Models (dMLLMs), such as LLaDA-V~\citep{you2025lladav}, Dream-VL~\citep{ye2025dreamvl}, and MMaDA~\citep{yang2025mmada}, which replace autoregressive left-to-right decoding with iterative discrete denoising over a masked canvas~\citep{nie2025large}.
Their arbitrary-order unmasking schedule is typically driven by confidence-based remasking~\citep{nie2025large,wu2025fastdllm}.

While the efficiency gains of parallel decoding and prefix KV caching are well established~\citep{wu2025fastdllm}, the role of confidence-ordered unmasking in visual hallucination remains largely unexamined.
Intuitively, unmasking the most confident tokens first should commit reliable visual facts before filling in uncertain details.
Existing training-free mitigations instead edit \emph{what} is predicted via logit contrast (VCD; \citealp{leng2024vcd}) or attention intervention~\citep{huang2024opera}, while recent dMLLM decoders rely on visual attention heuristics~\citep{cha2026aar,narnaware2026visage,lee2026vigsampler}, spatial de-redundancy~\citep{yuan2026vrcd}, latent refinement~\citep{xu2026steprefine}, or confidence-free ranking via a second pass with a full mask over all visual tokens~\citep{chen2026vigor}.

\begin{figure}[t]
    \centering
    \includegraphics[width=\linewidth]{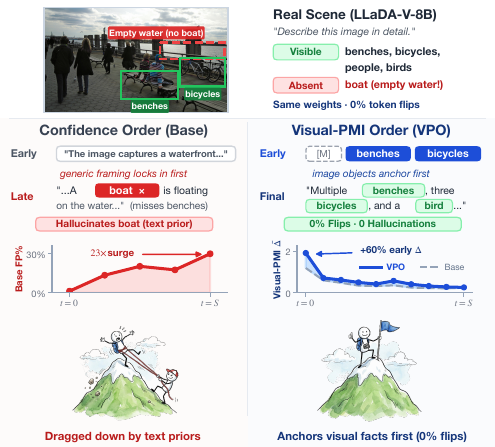}
    \caption{
        \textbf{The Confidence Trap in Diffusion MLLMs (LLaDA-V-8B, real MSCOCO trace).}
        \emph{Top}: Waterfront scene with benches, bicycles, and empty water (no boat).
        \emph{Left}: Confidence ordering (Base) commits generic framing early and hallucinates a \textit{boat} on empty water while missing benches, illustrating the late-stage hallucination rise.
        \emph{Right}: On the same image, \vpo{} (\textbf{$0\%$ token flips}) boosts early visual dependence to commit \textit{benches}/\textit{bicycles} early, and the caption omits any boat.
    }
    \label{fig:illustrate}
\end{figure}

\begin{figure*}[t]
    \centering
    \includegraphics[width=0.95\linewidth]{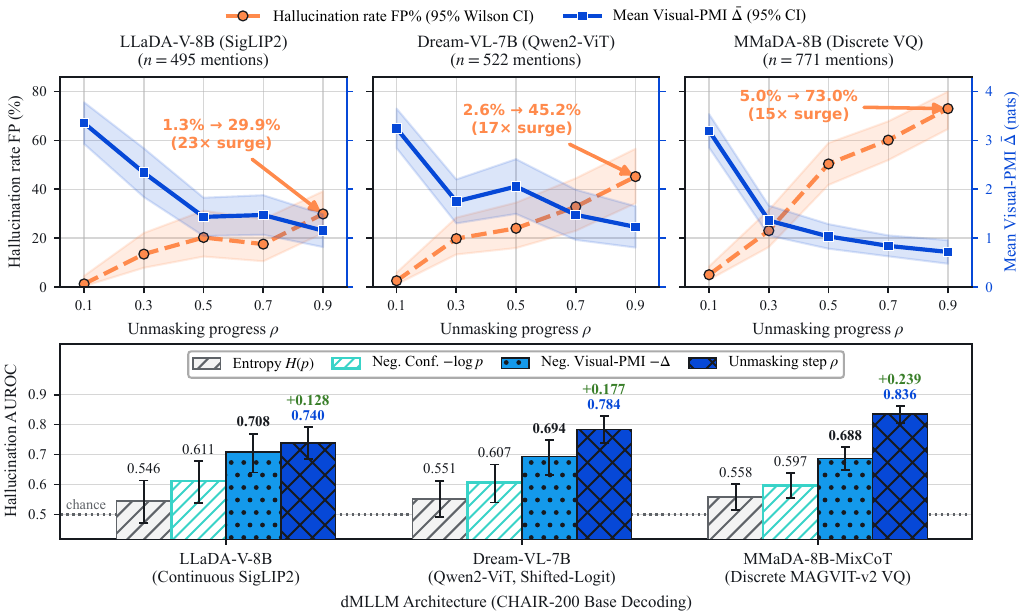}
    \caption{
        \textbf{The Visual-PMI Scissors Effect across three dMLLM architectures under confidence-based decoding on CHAIR-200.}
        \emph{Top}: Hallucination rate (orange dashed) and mean Visual-PMI (blue solid) exhibit opposing trends as unmasking progresses. Shaded regions indicate 95\% confidence intervals.
        \emph{Bottom}: Hallucination detection AUROC for four token-level indicators. Both $\rho$ and $-\vpmi$ clearly outperform confidence and entropy, with $\rho$ exceeding $-\log p$ by $0.128$--$0.239$ AUROC. Error bars denote 95\% bootstrap confidence intervals (2{,}000 resamples).
    }
    \label{fig:scissors}
\end{figure*}

In this work, we present a counter-intuitive finding: rather than safeguarding visual fidelity, confidence-ordered unmasking exposes a \textbf{Confidence Trap} (Figure~\ref{fig:illustrate}) where local confidence diverges from visual faithfulness, manifested as the \textbf{Visual-PMI Scissors Effect}.
Across LLaDA-V-8B (SigLIP2), Dream-VL-7B (Qwen2-ViT), and MMaDA-8B-MixCoT (discrete MAGVIT-v2 VQ), confidence ordering separates grounded objects from hallucinations in \emph{time} (Figure~\ref{fig:scissors}, top): early mentions are mostly grounded with high Visual Pointwise Mutual Information (Visual-PMI, $\vpmi$), whereas late-stage hallucination rates reach $15\times$--$23\times$ early levels as Visual-PMI decays.
Unmasking progress and negative Visual-PMI far outperform local confidence and entropy in detecting object hallucinations (Figure~\ref{fig:scissors}, bottom).

This trap reflects a direct objective mismatch: what makes a token locally predictable is not what makes it visually faithful.
A model may assign high confidence to \textit{boat} in a waterfront scene because boats fit the text, even when the image offers negative support ($\vpmi{<}0$; Figure~\ref{fig:illustrate}, Left).
In dMLLMs, this mismatch shapes generation because confidence also decides \emph{when} positions commit, turning early commitments into context for remaining masked slots.
Perturbing only unmasking priority at $0\%$ flips confirms that order substantially affects grounding: penalizing visual support (\anti{}) sharply degrades Object F1 and recall across all three models, while random ordering on LLaDA-V falls between \anti{} and Base (Figure~\ref{fig:gamma_causal}, right).

These findings motivate rethinking training-free hallucination mitigation in dMLLMs.
Existing decoders distort logits (VCD) or rely on attention heuristics or visual masking with trade-offs in recall, repetition, or fluency (Section~\ref{subsec:intervention_tax}), while post-hoc truncation slides inward along a degrading Precision--Recall curve (Figure~\ref{fig:pareto}, right).
If the failure stems from misaligned priority, mitigating hallucination need not distort \emph{what} is predicted: committing visually supported tokens earlier can better constrain subsequent generation and curb unsupported object mentions during later steps.

We therefore propose \textbf{Visual-PMI Ordering (\vpo{})}.
Keeping argmax predictions fixed ($0\%$ token flips), we adjust \emph{only} unmasking priority by adding a weighted Visual-PMI bonus to native confidence (Section~\ref{sec:method}).
Dropping visual tokens in the auxiliary pass keeps overhead lightweight ($\sim 6\%$ uncached FLOPs) and compatible with Fast-dLLM prefix KV caching.
Because \vpo{} realigns \emph{vertical} (cross-step) priority with visual evidence while VRCD curbs \emph{horizontal} (same-step) repetition, the two decoders compose directly in log-space.

Despite its simplicity, \vpo{} succeeds across both process and outcome checks.
It commits matched ground-truth objects earlier on LLaDA-V and Dream-VL; against six recent dMLLM decoders, standalone \vpo{} cuts Dream-VL CHAIR$_S$ by $9.0$ points while lifting recall, leads LLaDA-V CHAIR-500 F1 ($71.59$, beating exact decoding), and lifts AMBER-Relation by $+6.7\%$, while VRCD+\vpo{} reaches $73.42$ Dream-VL F1 with below-Base perplexity and top dual-judge scores (Section~\ref{sec:experiments}).
Negative controls delimit where effects stay neutral, including LLaDA-V AMBER-Gen raw CHAIR, exact LLaDA-V CHAIR-500, discrete-VQ MMaDA, and single-object VQA (Section~\ref{subsec:boundaries}), clarifying when unmasking order shapes grounding.
\section{Related Work}
\label{sec:related}

\paragraph{Diffusion MLLMs.}
Absorbing masks~\citep{austin2021d3pm} allow time-independent prediction of missing tokens~\citep{ou2025radd,zheng2025masked}.
Building on masked discrete diffusion~\citep{lou2024sedd,sahoo2024mdlm,shi2024simplified} and text dLLMs~\citep{nie2025large,ye2025dream}, recent dMLLMs span diverse visual interfaces: LLaDA-V~\citep{you2025lladav} projects continuous SigLIP2~\citep{tschannen2025siglip2} embeddings, Dream-VL~\citep{ye2025dreamvl} pairs Qwen2-ViT~\citep{wang2024qwen2vl} with shifted-logit diffusion, and MMaDA~\citep{yang2025mmada} encodes images as discrete MAGVIT-v2~\citep{yu2024magvitv2} VQ tokens without CLIP/SigLIP.
At inference, Fast-dLLM~\citep{wu2025fastdllm} accelerates bidirectional decoding via approximate prefix KV caching.
We study all three under cached and exact decoding.

\paragraph{Unmasking order in discrete diffusion.}
Unlike AR models, masked diffusion unmasks slots in arbitrary order~\citep{kim2025train}.
Mask-Predict remasks uncertain words~\citep{ghazvininejad2019maskpredict}, MaskGIT keeps high-confidence image tokens~\citep{chang2022maskgit}, ReMDM revisits committed tokens~\citep{wang2025remdm}, and Dimple uses confidence to adapt the number of tokens decoded per step~\citep{yu2025dimple}.
By contrast, we study \emph{which} positions to unmask first in dMLLMs, showing that confidence ordering concentrates hallucinations late as visual support decays, and that penalizing visual support sharply degrades Object F1 and recall across all three models.

\paragraph{Training-free hallucination mitigation.}
Extending contrastive decoding~\citep{li2023contrastive}, AR MLLM decoders mostly edit \emph{what} is predicted via logit contrast (VCD, \citealp{leng2024vcd}; ICD, \citealp{wang2024icd}; M3ID, \citealp{favero2024m3id}; HALC, \citealp{chen2024halc}), attention edits (OPERA, \citealp{huang2024opera}; PAI, \citealp{liu2024pai}), or post-hoc revision~\citep{zhou2024lure}.
Recent dMLLM methods span three routes:
(i) \emph{attention ordering/de-redundancy}: AAR~\citep{cha2026aar} ranks by visual attention mass, VISAGE~\citep{narnaware2026visage} penalizes spatial attention entropy, VIG-Sampler~\citep{lee2026vigsampler} combines attention mass with similarity, and VRCD~\citep{yuan2026vrcd} penalizes same-step overlap to curb repetition;
(ii) \emph{latent refinement}: StepRefine~\citep{xu2026steprefine} applies soft-embedding updates during entropy spikes; and
(iii) \emph{counterfactual ordering}: concurrent VIGOR~\citep{chen2026vigor} masks visual tokens (full-length pass) and ranks by visual gain without $\log p$.
On LLaDA-V (CHAIR-500, AMBER-Gen), attention/refinement decoders trade away Recall, coverage, or diversity, while VIGOR's full-mask pass nearly doubles repetition ($2.11\%$) and stalls Recall; echoing classifier-free guidance~\citep{ho2022cfg}, \vpo{} anchors $\log p + \gamma\vpmi$ via a lightweight drop-image branch and composes orthogonally with VRCD.

\section{Preliminaries}
\label{sec:prelim}

\subsection{Masked Diffusion MLLMs and Caching}
\label{subsec:prelim_dmllm}

Given visual input $V$ and prompt $q$, a dMLLM generates $y = (y_1, \dots, y_L)$ by denoising $y^{(0)} = (\mask, \dots, \mask)$ over $S$ steps ($t = 0, \dots, S{-}1$), partitioned into sequential blocks of size $B \le L$ ($B{=}L$ is global diffusion).
At step $t$, letting $\mathcal{M}^{(t)} = \{i : y_i^{(t)} = \mask\}$ in the active block, standard greedy confidence decoding~\citep{nie2025large,you2025lladav} computes:
\begin{align}
x_{0,i}^{(t)} &= \arg\max_{w \in \mathcal{V}} \log p_\theta(w \mid V, q, y^{(t)}), \label{eq:prelim_what} \\
s_i^{\text{conf}}(t) &= \log p_\theta(x_{0,i}^{(t)} \mid V, q, y^{(t)}), \label{eq:prelim_when}
\end{align}
and commits the top-$k_t$ masked positions ranked by $s_i^{\text{conf}}(t)$.
Each committed token $y_i$ has normalized unmasking progress $\rho_i = t_i / \max(1, S{-}1) \in [0, 1]$.
To accelerate inference ($\sim 5\times$ on LLaDA-V), Fast-dLLM~\citep{wu2025fastdllm} caches prompt (visual + instruction) KV states and refreshes them every 32~steps, freezing visual KV states against newly unmasked text between refreshes.

\subsection{Token-Level Visual-PMI}
\label{subsec:prelim_vpmi}

To separate image-specific support from linguistic predictability, we define the token-level \textbf{Visual Pointwise Mutual Information (Visual-PMI)}~\citep{church1990pmi} at slot $i$:
\begin{equation}
\label{eq:vpmi_def}
\vpmi_i^{(t)}(w)
\triangleq \log \tfrac{p_\theta(w \mid V,c_t)}{p_\theta(w \mid c_t)}
\approx \log \tfrac{p_\theta(V \mid w,c_t)}{p_\theta(V \mid c_t)},
\end{equation}
where $c_t=(q,y^{(t)})$ denotes the text context and $p_\theta(w\mid c_t)$ approximates the marginal text-only prior via a drop-image null prompt containing only $q$ and partial canvas $y^{(t)}$ with visual tokens removed (exact under calibrated marginalization).
Domain-conditional PMI also reweights zero-shot answer choices~\citep{holtzman2021surface}.
Positive $\vpmi_i^{(t)}(w) > 0$ reflects incremental visual support beyond $c_t$, whereas $\vpmi_i^{(t)}(w) \le 0$ signals no added image support; $\vpmi$ thus measures image dependence, not truth (misperceptions can yield $\vpmi > 0$).
For brevity, we write $\vpmi_i^{(t)} \triangleq \vpmi_i^{(t)}(x_{0,i}^{(t)})$ for the Visual-PMI of the greedy candidate token at masked position $i$ during denoising step $t$ of generation.

\section{The Confidence Trap in Diffusion MLLMs}
\label{sec:confidence_trap}

In this section, we empirically trace how confidence-ordered unmasking affects visual grounding across three heterogeneous dMLLMs: LLaDA-V-8B (SigLIP2), Dream-VL-7B (Qwen2-ViT), and MMaDA-8B-MixCoT (discrete MAGVIT-v2 VQ).
For each object noun selected by standard greedy confidence decoding on MSCOCO CHAIR-200~\citep{rohrbach2018chair}, we record its unmasking progress $\rho_i$, local confidence $\log p_i$, predictive entropy $H(p_i)$, and Visual-PMI $\vpmi_i$ at its unmasking commit step.

\subsection{The Visual-PMI Scissors Effect}
\label{subsec:scissors}

As shown in Figure~\ref{fig:scissors} (Top), grouping object mentions by unmasking progress reveals a consistent \textbf{Visual-PMI Scissors Effect} across all three architectures.
Early in denoising, committed objects carry high visual support and are overwhelmingly grounded.
As generation unfolds, however, the two curves steadily diverge: mean Visual-PMI declines toward zero while hallucination rates reach $15\times$--$23\times$ early levels by the final quintile.
A similar trend holds under semi-autoregressive block decoding ($B{=}32$; Appendix~\ref{app:mmada_b32}).
Under confidence ordering, grounded mentions therefore concentrate early and errors concentrate late, although timing alone cannot establish whether late commitment causes errors or merely reflects harder objects.

\begin{figure*}[t]
    \centering
    \includegraphics[width=0.90\linewidth]{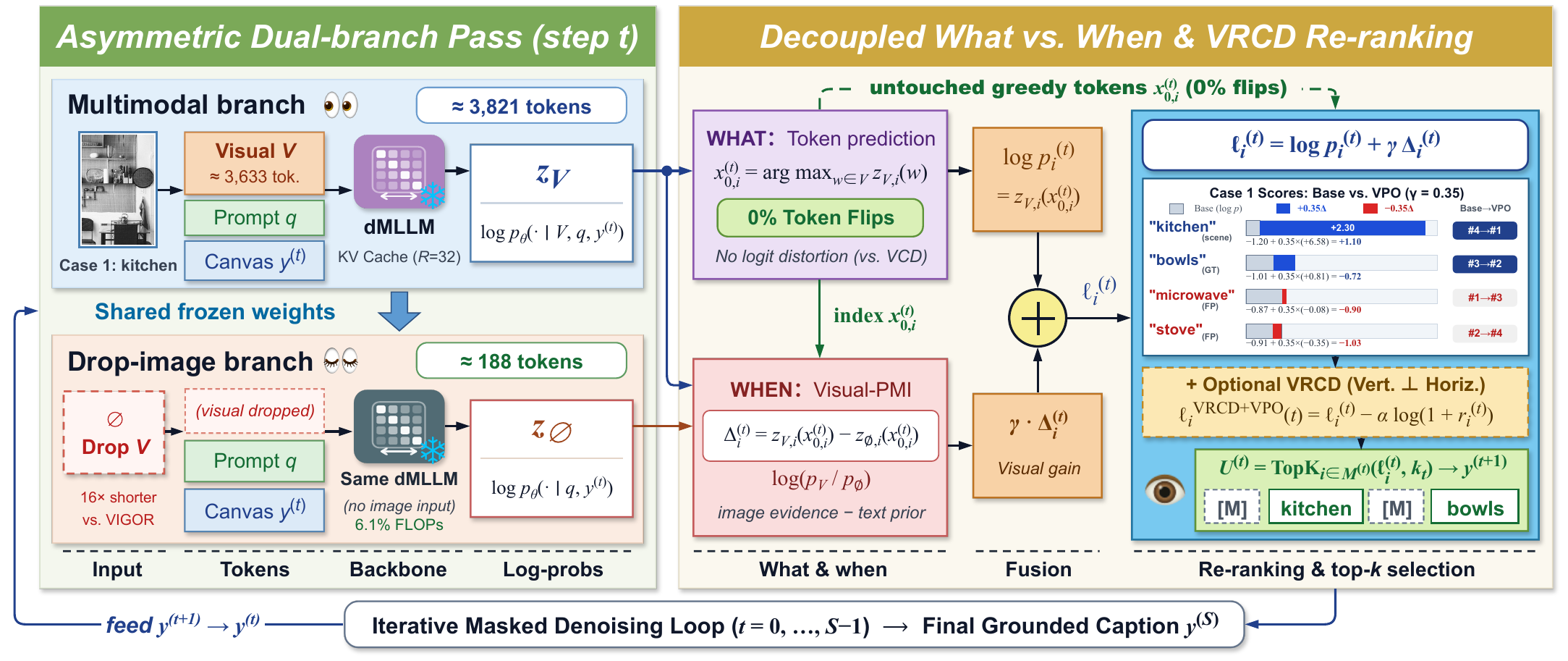}
    \caption{
        \textbf{Overview of Visual-PMI Ordering (\vpo{}) on MSCOCO Case~1 (kitchen).}
        \emph{Left (green)}: Shared frozen weights score tokens with and without visual tokens ($\sim 188$ \vs{} $\sim 3{,}821$; $6.1\%$ uncached FLOPs) to compute Visual-PMI.
        \emph{Right (gold)}: \vpo{} leaves argmax tokens untouched ($0\%$ flips, Eq.~\ref{eq:when_what}) and injects $\vpmi_i^{(t)}$ only into priority $\ell_i^{(t)}$ (Eq.~\ref{eq:when_score}), moving \textit{kitchen} and \textit{bowls} ahead of \textit{microwave} and \textit{stove} ($\gamma{=}0.35$), and composes with VRCD (Eq.~\ref{eq:vrcd_when}).
    }
    \label{fig:vpo_framework}
\end{figure*}

\subsection{When Confidence Fails to Reflect Visual Grounding}
\label{subsec:confidence_mismatch}

\paragraph{Local confidence poorly separates hallucinations.}
If late hallucinations were simply uncertain guesses, local confidence or entropy should flag them.
Figure~\ref{fig:scissors} (Bottom) shows the opposite: across all three models, $-\vpmi$ and $\rho$ outperform $-\log p$ in AUROC (cluster-bootstrap $p \le 0.050$) and separate grounded from hallucinated distributions (Mann--Whitney $U$, $p{<}10^{-8}$; Appendix~\ref{app:pvalues}).
While $\rho$ is constant across masked slots at a given step, $\vpmi$ varies across candidates and remains significantly linked to lower hallucination odds after controlling continuously for both $\log p$ and $\rho$ (linear and quadratic LRT $p{<}10^{-3}$; consistent across Stage $\times$ Confidence strata with positive CV gains; Appendix~\ref{app:cond_delta}).
Because trace analysis observes only committed mentions, we next test order intervention directly via controlled perturbations.

\paragraph{The Confidence Trap as an objective mismatch.}
By Eqs.~\ref{eq:prelim_when} and~\ref{eq:vpmi_def}, a candidate token's confidence equals its text-only log probability plus its Visual-PMI: $\log p_\theta(w \mid V, c_t) = \log p_\theta(w \mid c_t) + \vpmi_i^{(t)}(w)$.
Local confidence therefore conflates linguistic predictability with image-specific support: a token that fits the text can score high even when the image adds little or negative support ($\vpmi \le 0$).
In the LLaDA-V waterfront trace of Figure~\ref{fig:illustrate}, the model predicts a nonexistent \textit{boat} late in decoding ($\rho{=}0.87$) with $\vpmi{=}{-}0.41$, meaning the image actually lowers its probability relative to text alone (heatmaps in Appendix~\ref{app:qualitative}).
In dMLLMs, this mismatch directly shapes generation because confidence decides \emph{when} positions commit, turning early commitments into context for remaining masked slots (and under Fast-dLLM prefix caching, visual KV states stay frozen between refreshes).

\subsection{Probing the Role of Unmasking Order}
\label{subsec:order_probing}

To test whether unmasking order directly affects grounding rather than merely reflecting object difficulty, we hold every local argmax prediction fixed ($0\%$ token flips) and perturb \emph{only} unmasking priority via negative Visual-PMI weighting (\anti{}, $\gamma{=}{-}0.5$) and uniform Random ordering.
As shown in Figure~\ref{fig:gamma_causal} (Middle--Right), penalizing visual support consistently degrades Object F1, recall, and lexical diversity across all three architectures (even where raw hallucination counts drop alongside recall on Dream-VL and MMaDA; Table~\ref{tab:cross_arch}).
On LLaDA-V, Object F1 progresses monotonically across the four schedules from \anti{} through Random and Base up to \vpo{} (Appendix~\ref{app:order}).
Unmasking priority therefore directly shapes visual grounding quality, motivating the priority realignment introduced in Section~\ref{sec:method}.

\section{Mitigating Visual Hallucinations via Visual-PMI Ordering}
\label{sec:method}

\subsection{Decoupling Token Prediction from Unmasking Priority}
\label{subsec:intervention_tax}

Each denoising step makes two decisions: \emph{what} token to predict at each masked slot, and \emph{when} to commit it.
Confidence decoding ties both to one distribution, using local predictability as commitment priority.
Yet a token easily guessed from text may lack image support, whereas a high relative visual gain can still carry low multimodal probability, promoting unnatural or repetitive tokens.
Priority should therefore combine local predictability with image-specific support while keeping greedy token predictions fixed.
In contrast, logit-contrastive decoders (\what{}, VCD; \citealp{leng2024vcd}) alter predictions, attention heuristics (AAR; \citealp{cha2026aar}) face attention sinks, and post-hoc pruning (Sent-Stop) loses recall and F1 (Figure~\ref{fig:pareto}).

\subsection{Visual-PMI Ordering (\vpo{})}
\label{subsec:when_decoding}

\begin{algorithm}[t]
\caption{Visual-PMI Ordering (\vpo{})}
\label{alg:when}
\footnotesize
\begin{algorithmic}[1]
\Require Image $V$, prompt $q$, length $L$, steps $S$, weight $\gamma{>}0$
\State Initialize canvas $y^{(0)} \leftarrow (\mask, \dots, \mask) \in \mathcal{V}^L$
\For{$t = 0, \dots, S{-}1$}
    \State $\mathcal{M}^{(t)} \leftarrow \{i \in \text{active block} : y_i^{(t)} = \mask\}$
    \State $z_V \leftarrow \log p_\theta(\cdot \mid V, q, y^{(t)})$ \Comment{multimodal}
    \State $z_\emptyset \leftarrow \log p_\theta(\cdot \mid q, y^{(t)})$ \Comment{drop-image, $\sim$6\% FLOPs}
    \ForAll{$i \in \mathcal{M}^{(t)}$}
        \State $x_{0,i}^{(t)} \leftarrow \arg\max_{w \in \mathcal{V}} z_{V,i}(w)$ \Comment{0\% token flips}
        \State $\vpmi_i^{(t)} \leftarrow z_{V,i}(x_{0,i}^{(t)}) - z_{\emptyset,i}(x_{0,i}^{(t)})$
        \State $\ell_i^{(t)} \leftarrow z_{V,i}(x_{0,i}^{(t)}) + \gamma\,\vpmi_i^{(t)}$
    \EndFor
    \If{VRCD enabled} \Comment{horizontal penalty}
        \State Top-$W$ by $\ell_i^{(t)}$: $\ell_i^{(t)} \leftarrow \ell_i^{(t)} - \alpha \log(1{+}r_i^{(t)})$
    \EndIf
    \State $\mathcal{U}^{(t)} \leftarrow \operatorname{TopK}_{i \in \mathcal{M}^{(t)}}(\ell_i^{(t)}, k_t)$
    \State $y_i^{(t+1)} \leftarrow x_{0,i}^{(t)}$ for $i \in \mathcal{U}^{(t)}$, else $y_i^{(t)}$
\EndFor
\State \Return $y^{(S)}$
\end{algorithmic}
\end{algorithm}

\vpo{} leaves each step's local argmax untouched ($0\%$ within-step flips) and adds Visual-PMI \emph{only} to unmasking priority (Figure~\ref{fig:vpo_framework}; Algorithm~\ref{alg:when}):
\begin{align}
x_{0,i}^{(t)} &= \arg\max_{w \in \mathcal{V}} \log p_\theta(w \mid V, q, y^{(t)}), \label{eq:when_what} \\
\ell_i^{(t)}  &= \log p_\theta(x_{0,i}^{(t)} \mid V, q, y^{(t)}) + \gamma\,\vpmi_i^{(t)}, \label{eq:when_score}
\end{align}
committing the top-$k_t$ masked positions ranked by $\ell_i^{(t)}$ ($\gamma \in [0.25, 0.35]$).
Substituting Eq.~\ref{eq:vpmi_def} into Eq.~\ref{eq:when_score} (with $x = x_{0,i}^{(t)}$ and $c_t = (q, y^{(t)})$) yields
\begin{align*}
\ell_i^{(t)} &= (1{+}\gamma)\log p_\theta(x \mid V, c_t) - \gamma \log p_\theta(x \mid c_t) \\
             &= \log p_\theta(x \mid c_t) + (1{+}\gamma)\,\vpmi_i^{(t)}.
\end{align*}
Thus \vpo{} preserves linguistic predictability while increasing the relative weight on image-specific support ($1{+}\gamma$), avoiding low-probability promotions and updating the committed canvas for subsequent denoising steps (Figure~\ref{fig:vpo_framework}, right).

\begin{table*}[t]
    \centering
    \caption{\textbf{Results for LLaDA-V-8B on CHAIR-500 ($N{=}500$) and AMBER-Gen ($N{=}1{,}004$).}
        Bold marks the best result, and underlining marks the second-best Fast-dLLM result.
        Avg F1 is the mean F1 across both benchmarks, and PPL is Mistral-7B perplexity.
        C / A gives per-image inference time in seconds on CHAIR-500 and AMBER-Gen, respectively.
        $^{*}$ marks a significant difference from Base ($p{<}0.05$, see Appendix~\ref{app:pvalues}).}
    \label{tab:main_chair500}
    \small
    \setlength{\tabcolsep}{4.0pt}
    \resizebox{\linewidth}{!}{%
    \begin{tabular}{l ccccccc c cccccc c c}
        \toprule
        & \multicolumn{7}{c}{\textbf{MSCOCO CHAIR-500} ($N{=}500, L{=}128, S{=}64$)} & & \multicolumn{6}{c}{\textbf{AMBER-Generative} ($N{=}1{,}004, L{=}64, S{=}32$)} & \textbf{Avg} & \textbf{s/im} \\
        \cmidrule(lr){2-8} \cmidrule(lr){10-15}
        \textbf{Method (LLaDA-V-8B)} & \textbf{CS $\downarrow$} & \textbf{CI $\downarrow$} & \textbf{Rec $\uparrow$} & \textbf{F1 $\uparrow$} & \textbf{Rep\% $\downarrow$} & \textbf{D2\% $\uparrow$} & \textbf{PPL $\downarrow$} & & \textbf{CH $\downarrow$} & \textbf{Cov $\uparrow$} & \textbf{Hal $\downarrow$} & \textbf{Cog $\downarrow$} & \textbf{F1 $\uparrow$} & \textbf{Rep\% $\downarrow$} & \textbf{F1 $\uparrow$} & \textbf{C / A} \\
        \midrule
        \multicolumn{17}{l}{\emph{Fast-dLLM Prefix KV-Cached: Existing Baselines}} \\
        Base (Confidence)                          & 26.80 & 13.75 & 58.52 & 69.73 & 1.20 & 79.3 & 6.94 & & \textbf{3.9} & 35.2 & \textbf{11.8} & 0.5 & 51.53 & 1.04 & 60.63 & 3.5 / 1.2 \\
        \what{} ($\gamma{=}0.5$, VCD-style)                 & 26.00 & 12.82 & 58.69 & 70.15 & 1.22 & 80.3 & 7.17 & & \underline{4.0} & \underline{37.6} & 13.2 & \textbf{0.4} & \underline{54.02} & 0.96 & 62.09 & 4.7 / 2.0 \\
        AAR~\citep{cha2026aar}                     & 26.20 & 13.09 & 57.71 & 69.36 & 0.86 & 79.6 & 7.67 & & \underline{4.0} & 35.1 & \underline{11.9} & 0.5 & 51.41 & 0.96 & 60.39 & 2.7 / 1.3 \\
        VISAGE~\citep{narnaware2026visage}         & 26.00 & 13.65 & 58.29 & 69.60 & 1.20 & 79.1 & 6.87 & & 4.5 & 34.5 & 13.2 & 0.6 & 50.69 & 1.00 & 60.15 & 2.7 / 1.2 \\
        VIG-Sampler~\citep{lee2026vigsampler}      & 23.80 & 12.73 & 56.78 & 68.80 & \textbf{0.09} & 73.2 & \textbf{5.05} & & 4.4 & 36.2 & 13.4 & \textbf{0.4} & 52.53 & \textbf{0.04} & 60.67 & 2.7 / 1.3 \\
        StepRefine~\citep{xu2026steprefine}        & \underline{23.40} & 12.96 & 56.03 & 68.17 & 1.49 & 79.5 & 6.91 & & 4.1 & 34.5 & 12.5 & 0.5 & 50.74 & 1.02 & 59.46 & 3.1 / 1.4 \\
        VRCD~\citep{yuan2026vrcd}                  & 26.80 & 13.52 & \textbf{60.78} & \underline{71.39} & \underline{0.28} & 79.8 & \underline{5.98} & & \textbf{3.9} & 35.0 & 12.1 & 0.5 & 51.31 & \underline{0.29} & 61.35 & 2.7 / 1.3 \\
        VIGOR~\citep{chen2026vigor}                & \textbf{21.60} & \textbf{11.35} & 58.40 & 70.41 & 2.11 & \textbf{85.7} & 9.13 & & 4.7 & \textbf{38.6} & 13.6 & 0.5 & \textbf{54.99} & 1.62 & \underline{62.70} & 5.4 / 2.5 \\
        \midrule
        \multicolumn{17}{l}{\emph{Fast-dLLM Prefix KV-Cached: Ours (Visual-PMI Ordering, $0\%$ token flips)}} \\
        \rowcolor[HTML]{EEF4FF}
        \textbf{\vpo{} ($\gamma{=}0.25$, Ours)}             & 24.00 & \underline{12.05} & 57.94 & 69.86 & 1.21 & 82.2 & 7.37 & & 4.3 & 37.1 & 13.8 & \textbf{0.4} & 53.46 & 1.05 & 61.66 & 4.7 / 2.0 \\
        \rowcolor[HTML]{EEF4FF}
        \textbf{\vpo{} ($\gamma{=}0.35$, Ours)}             & 24.00 & 12.07 & \underline{60.37} & \textbf{71.59}$^{*}$ & 1.22 & \underline{82.8} & 7.35 & & 4.5 & 37.5 & 13.6 & \textbf{0.4} & 53.85 & 1.06 & \textbf{62.72} & 4.7 / 2.0 \\
        \rowcolor[HTML]{EEF4FF}
        \textbf{VRCD + \vpo{} ($\gamma{=}0.25$, Ours)} & 25.40 & 12.33 & 60.14 & 71.34$^{*}$ & 0.36 & 82.5 & 6.27 & & 4.6 & \underline{37.6} & 14.0 & 0.5 & 53.93 & 0.33 & 62.64 & 4.7 / 2.0 \\
        \midrule
        \multicolumn{17}{l}{\emph{Exact Uncached Bidirectional Forward ($5\times$--$10\times$ slower)}} \\
        Base (Exact)                               & 25.60 & 12.42 & 60.08 & 71.27 & 1.04 & 85.0 & 7.04 & & 4.4 & 35.6 & 12.6 & 0.5 & 51.88 & 0.87 & 61.58 & 23.9 / 11.8 \\
        \rowcolor[HTML]{EEF4FF}
        \vpo{} ($\gamma{=}0.25$, Exact)                     & 25.20 & 12.87 & 59.62 & 70.80 & 1.01 & 86.8 & 7.26 & & 5.6 & 38.2 & 17.6 & 0.6 & 54.39 & 0.98 & 62.60 & 25.9 / 12.6 \\
        \bottomrule
    \end{tabular}}
\end{table*}

\paragraph{Efficiency and orthogonal composition.}
Unlike VCD, which doubles compute with a corrupted image, our drop-image branch removes visual tokens altogether (Figure~\ref{fig:vpo_framework}, left), reducing the auxiliary pass to $\sim 6\%$ of uncached FLOPs.
Even under Fast-dLLM prefix caching, \vpo{} remains faster than full-mask VIGOR and $5\times$--$6\times$ faster than exact uncached decoding (see Table~\ref{tab:main_chair500} and Appendix~\ref{app:efficiency} for per-image latencies).
Because VRCD~\citep{yuan2026vrcd} suppresses \emph{horizontal} (same-step) repetition while \vpo{} realigns \emph{vertical} (cross-step) priority with visual evidence, they compose directly in log-space within VRCD's top-$W$ window ($W{=}\lceil \lambda k_t \rceil$, Figure~\ref{fig:vpo_framework}, right):
\begin{equation}
\label{eq:vrcd_when}
\ell_i^{\text{VRCD+VPO}}(t) = \ell_i^{(t)} - \alpha \log\big(1 + r_i^{(t)}\big),
\end{equation}
with VRCD's spatial redundancy score $r_i^{(t)}$ ($\alpha{=}1.5, \lambda{=}2.0$), cleanly recovering VRCD at $\gamma{=}0$ and standalone \vpo{} at $\alpha{=}0$.

\section{Experiments}
\label{sec:experiments}

We evaluate \vpo{} on open-ended captioning, relational verification, and short-form VQA to test (i) whether pure reordering improves grounding across dMLLMs without hurting recall or fluency, (ii) whether it composes cleanly with orthogonal decoders, and (iii) where its regime boundaries lie.

\paragraph{Experimental Setups.}
We test LLaDA-V-8B, Dream-VL-7B, and MMaDA-8B-MixCoT on MSCOCO CHAIR-200/500~\citep{rohrbach2018chair} and AMBER-\allowbreak Generative~\citep{wang2023amber} against six recent dMLLM decoders using official defaults, plus AMBER-\allowbreak Discriminative, HallusionBench~\citep{guan2024hallusionbench}, POPE-\allowbreak adversarial~\citep{li2023pope}, and MMStar~\citep{chen2024mmstar} on a 24\,GB RTX~4090 GPU.
Protocols and all exact $p$-values (paired bootstrap, McNemar, and Wilcoxon) appear in Appendix~\ref{app:details} and summary Table~\ref{tab:app_pvalues}.

\subsection{Main Open-Ended Captioning Results}
\label{subsec:main_results}

\paragraph{Process check: earlier ground-truth commitment.}
Tracking identical ground-truth objects mentioned by both Base and \vpo{} on CHAIR-200 confirms that \vpo{} commits matched objects significantly earlier on LLaDA-V and Dream-VL (paired Wilcoxon $p{<}10^{-5}$; Table~\ref{tab:app_pvalues}, Appendix~\ref{app:heatmaps}).

\paragraph{LLaDA-V-8B (CHAIR-500 \& AMBER-Gen).}
Table~\ref{tab:main_chair500} compares all six recent baselines across both captioning benchmarks.
Attention decoders (AAR, VISAGE, VIG-Sampler) and StepRefine trade away CHAIR-500 recall or diversity (VIG-Sampler drops D2 to $73.2\%$); on AMBER-Gen, AAR, VISAGE, StepRefine, and VRCD do not improve coverage over Base, while VIG-Sampler ($36.2$) still lags \vpo{}.
By contrast, \vpo{} ($0.35$) achieves the highest CHAIR-500 F1 ($71.59$) and dual-benchmark average F1 while significantly lifting AMBER coverage and F1 at matched caption length, though AMBER raw CHAIR does not decrease.
Concurrent VIGOR achieves the lowest raw CHAIR-500 errors and top AMBER coverage, independently corroborating counterfactual ordering; yet dropping $\log p$ stalls CHAIR-500 recall and F1, causes the worst repetition on both benchmarks and the worst CHAIR-500 perplexity ($9.13$), and requires a much heavier full-mask pass.
The same trends hold on CHAIR-200 under both global ($B{=}128$) and semi-AR ($B{=}32$) decoding schedules (provided in Appendix~\ref{app:chair200_full}).

\begin{figure*}[t]
    \centering
    \includegraphics[width=0.78\linewidth]{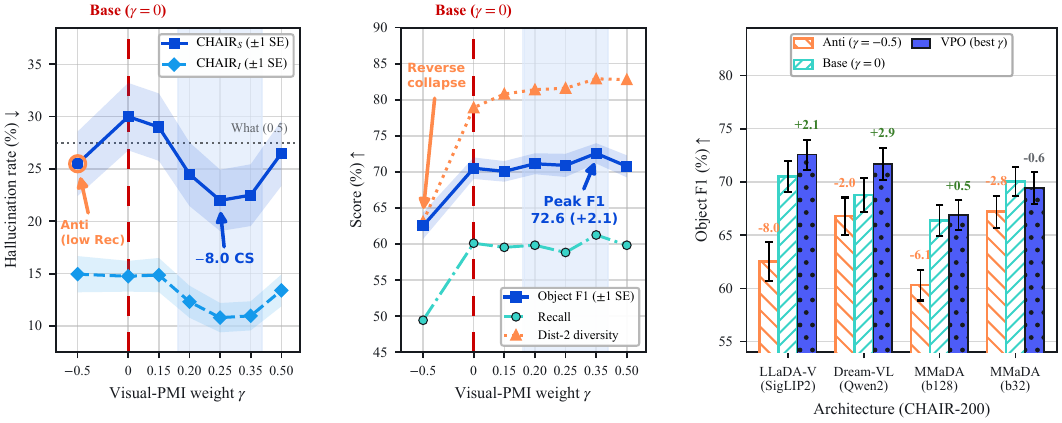}
    \caption{
        \textbf{Sensitivity to $\gamma$ and cross-architecture order probing (CHAIR-200, $0\%$ token flips).}
        \emph{Left \& Middle}: On LLaDA-V-8B, \vpo{} improves smoothly over $\gamma \in [0.20, 0.35]$, lowering CHAIR errors while lifting Object F1 and lexical diversity; together with Random and negative-$\vpmi$ \anti{}, Object F1 progresses monotonically across the four schedules.
        \emph{Right}: Penalizing visual support (\anti{}) consistently degrades Object F1 across all three architectures (including MMaDA under both $B{=}128$ and $B{=}32$).
    }
    \label{fig:gamma_causal}
\end{figure*}

\begin{table}[t]
    \centering
    \caption{\textbf{Cross-architecture CHAIR-200 results for Dream-VL-7B and MMaDA-8B-MixCoT ($N{=}200$, exact uncached).} \textbf{Bold}: best; \underline{underline}: second-best (non-collapsed); $^{*}$ $p{<}0.05$ \vs{} Base (Appendix~\ref{app:pvalues}).}
    \label{tab:cross_arch}
    \small
    \setlength{\tabcolsep}{2.4pt}
    \resizebox{\columnwidth}{!}{%
    \begin{tabular}{l ccccccc}
        \toprule
        \textbf{Method} & \textbf{CS$\downarrow$} & \textbf{CI$\downarrow$} & \textbf{Rec$\uparrow$} & \textbf{F1$\uparrow$} & \textbf{Rep\%$\downarrow$} & \textbf{D2\%$\uparrow$} & \textbf{s/im} \\
        \midrule
        \multicolumn{8}{l}{\emph{Dream-VL-7B (Qwen2-ViT, Shifted-Logit, 100\% Exact Uncached)}} \\
        \anti{} ($\gamma{=}{-}0.5$) & 34.00 & 16.63 & 55.70 & 66.78 & 1.68 & 71.3 & 5.5 \\
        Base ($\gamma{=}0$) & 41.00 & 19.35 & 59.97 & 68.79 & 0.74 & 83.8 & 5.5 \\
        \what{} ($\gamma{=}0.5$)     & 32.00$^{*}$ & 15.42$^{*}$ & 60.97 & 70.86 & 0.83 & 84.2 & 5.5 \\
        AAR & 17.00 & 9.90 & 50.57 & 64.78 & 7.61 & 68.7 & 3.9 \\
        VISAGE & 40.50 & 18.32 & 62.25 & 70.65 & 0.68 & 83.8 & 3.9 \\
        VIG-Sampler & \underline{31.00} & \underline{14.12} & 63.25 & 72.85 & \textbf{0.00} & 84.8 & 4.0 \\
        StepRefine & 36.00 & 18.10 & 61.25 & 70.09 & 0.73 & 83.8 & 4.8 \\
        VRCD & 35.50 & 16.61 & \textbf{65.10} & \underline{73.12} & \underline{0.16} & 84.6 & 4.0 \\
        VIGOR & \textbf{28.50}$^{*}$ & \textbf{12.68}$^{*}$ & 60.83 & 71.71$^{*}$ & 2.06 & \textbf{87.1} & 7.9 \\
        \rowcolor[HTML]{EEF4FF}
        \textbf{\vpo{} ($0.25$, Ours)} & 32.00$^{*}$ & 16.06$^{*}$ & 62.54 & 71.68$^{*}$ & 0.83 & 85.7 & 5.4 \\
        \rowcolor[HTML]{EEF4FF}
        \vpo{} ($0.35$, Ours) & 37.50 & 17.59 & 61.40 & 70.37 & 0.79 & \underline{86.9} & 5.4 \\
        \rowcolor[HTML]{EEF4FF}
        \textbf{VRCD+VPO ($0.25$)} & 32.50$^{*}$ & 14.85$^{*}$ & \underline{64.53} & \textbf{73.42}$^{*}$ & 0.45 & 86.3 & 5.6 \\
        \midrule
        \multicolumn{8}{l}{\emph{MMaDA-8B-MixCoT (Discrete MAGVIT-v2 VQ, Official $B{=}32$)}} \\
        \anti{} ($\gamma{=}{-}0.5$) & 43.50 & 24.06 & 60.26 & 67.20$^{*}$ & 0.97 & 91.8 & 8.5 \\
        Base ($\gamma{=}0$) & \textbf{47.50} & \textbf{25.12} & 65.81 & \textbf{70.05} & \textbf{0.75} & 93.2 & 8.6 \\
        \what{} ($\gamma{=}0.5$)     & 50.50 & 27.53 & 65.24 & 68.67 & 0.87 & \textbf{93.6} & 8.8 \\
        \rowcolor[HTML]{EEF4FF}
        \vpo{} ($\gamma{=}0.25$)     & 49.00 & 26.55 & 65.81 & 69.42 & 1.17 & 93.1 & 8.9 \\
        \rowcolor[HTML]{EEF4FF}
        \vpo{} ($\gamma{=}0.35$)     & 49.00 & 28.66 & \textbf{65.95} & 68.54 & 1.00 & 92.8 & 9.1 \\
        \bottomrule
    \end{tabular}}
\end{table}

\paragraph{Cross-architecture generalization.}
Table~\ref{tab:cross_arch} confirms that these gains transfer directly to exact uncached Dream-VL-7B.
\vpo{} ($0.25$) significantly reduces both sentence- and instance-level hallucinations while lifting recall and Object F1, matching VIGOR at far lower repetition and faster inference, whereas AAR collapses into repetition.
Stacking with VRCD pushes Dream-VL to its highest F1 ($73.42$) and top three-benchmark mean F1 at low repetition, with matching gains on full Dream-VL AMBER-Gen (see Table~\ref{tab:app_dream_amber} in Appendix~\ref{app:cross_arch}).
On discrete-VQ MMaDA, perceptual errors cap full-caption F1 despite early-block reordering gains (see Section~\ref{subsec:boundaries} and Appendix~\ref{app:mmada_b32}).

\subsection{Orthogonal Stacking and Pareto Frontier}
\label{subsec:pareto}

\begin{figure*}[t]
    \centering
    \includegraphics[width=0.70\linewidth]{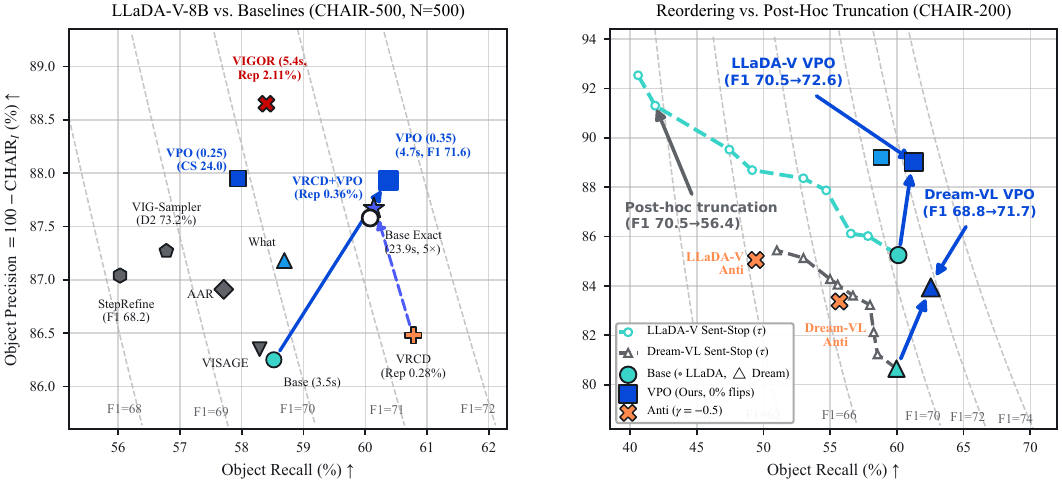}
    \caption{
        \textbf{Precision--Recall Pareto frontier against recent baselines and post-hoc truncation.}
        \emph{Left}: On CHAIR-500, \vpo{} ($0.35$) leads the iso-F1 frontier across all Fast-dLLM baselines and exact Base, while VRCD+VPO anchors the fidelity--fluency frontier at low repetition ($0.36\%$) and below-Base PPL ($6.27$).
        \emph{Right}: Post-hoc Sent-Stop slides \emph{inward} along a degrading curve, whereas reordering (\vpo{}) shifts the frontier \emph{outward}.
    }
    \label{fig:pareto}
\end{figure*}

Tables~\ref{tab:main_chair500}--\ref{tab:cross_arch} and Figure~\ref{fig:pareto} (Left) confirm that \vpo{} and VRCD fix complementary failure modes: VRCD suppresses same-step repetition while \vpo{} realigns cross-step priority with visual evidence.
Combining them via Eq.~\ref{eq:vrcd_when} lowers VRCD's CHAIR hallucinations on both LLaDA-V and Dream-VL and significantly raises AMBER coverage at near-zero repetition, with similar additive gains on AAR+Conf (Appendix~\ref{app:chair200_full}).
Unlike post-hoc Sent-Stop, which slides inward along a degrading curve, pure Visual-PMI reordering shifts the entire Precision--Recall frontier outward on both LLaDA-V and Dream-VL (Figure~\ref{fig:pareto}, right).

\subsection{Ablations and Fluency}
\label{subsec:sensitivity}

\vpo{} improves steadily over $\gamma \in [0.20, 0.35]$, with gains tapering at higher values. Figure~\ref{fig:gamma_causal} (left and middle) shows this sensitivity.
Cached LLaDA-V favors $\gamma{=}0.35$, while exact Dream-VL favors $\gamma{=}0.25$.
VRCD+VPO achieves the highest mean F1 across the three benchmarks at a fixed $\gamma{=}0.25$.

Across step budgets $S \in \{32, 64, 128\}$ (Table~\ref{tab:app_step_stride} in Appendix~\ref{app:steps}), gains strengthen under single-token unmasking ($S{=}128$, zero repetition) and persist at $S{=}32$, while reusing stale $\vpmi$ every two steps (Stride-2) significantly drops F1, confirming that visual dependence must be tracked dynamically.

\begin{table}[t]
    \centering
    \caption{\textbf{$2{\times}2$ ablation (LLaDA-V, CHAIR-200; Base PPL $6.87$).} Pure Gain uses VIGOR's Eq.~7 (Table~\ref{tab:app_ablation_2x2}).}
    \label{tab:ablation_2x2}
    \small
    \setlength{\tabcolsep}{4.0pt}
    \resizebox{\columnwidth}{!}{%
    \begin{tabular}{ll cccc}
        \toprule
        \textbf{Null} & \textbf{Scoring Rule} & \textbf{F1 $\uparrow$} & \textbf{Rep\% $\downarrow$} & \textbf{PPL $\downarrow$} & \textbf{s/im} \\
        \midrule
        Mask & Pure Gain (VIGOR) & 69.98 & 2.04 & 9.05 & 5.4 \\
        Mask & \vpo{} ($\log p{+}0.35\vpmi$) & 71.32 & \textbf{1.21} & 7.71 & 5.2 \\
        Drop & Pure Gain (VIGOR) & 71.29 & 1.49 & 9.41 & 4.8 \\
        \rowcolor[HTML]{EEF4FF}
        \textbf{Drop} & \textbf{\vpo{} ($\log p{+}0.35\vpmi$)} & \textbf{72.57} & 1.22 & \textbf{7.47} & \textbf{4.7} \\
        \bottomrule
    \end{tabular}}
\end{table}

Our $2{\times}2$ ablation (Table~\ref{tab:ablation_2x2}; full results in Table~\ref{tab:app_ablation_2x2}) isolates both choices: under either null branch, anchoring $\log p$ lifts F1 while curbing repetition and VIGOR's Mistral-7B~\citep{jiang2023mistral} perplexity spike (still above Base); under either scoring rule, dropping visual tokens lifts F1 faster (with slightly higher pure-gain perplexity).

Two independent blind VLM judges (Qwen2.5-VL-3B, \citealp{bai2025qwen25vl}; Qwen3-VL-4B, \citealp{bai2025qwen3vl}; Appendix~\ref{app:quality}) confirm that VIGOR inflates perplexity without judge gains over Base, whereas \vpo{} improves all four axes and VRCD+VPO lowers perplexity below Base while significantly outperforming Base and VIGOR on all axes; none of the four multi-component variants in Appendix~\ref{app:upgrades} outperforms our scalar rule in Eq.~\ref{eq:when_score}.

\subsection{Regime Boundaries and Short-Form VQA}
\label{subsec:boundaries}

\paragraph{Cached \vs{}\hspace{0.4em}exact inference.}
Disabling caching on LLaDA-V lowers baseline CHAIR-500 errors (Table~\ref{tab:main_chair500} and Appendix~\ref{app:exact_vqa}), leaving exact \vpo{} neutral on CHAIR-500 while still lifting AMBER-Gen F1.
Yet cached \vpo{} ($0.35$) runs $5\times$--$6\times$ faster while beating Base Exact on both benchmarks, and exact \vpo{} still cuts Dream-VL hallucinations substantially (Table~\ref{tab:cross_arch}), confirming that order matters whenever confidence and visual support diverge.

\paragraph{Discrete-VQ encoders.}
MMaDA's coarse MAGVIT-v2 codebook ($w_{\text{clip\_vit}}{=}\text{False}$) yields visually triggered misidentifications with positive Visual-PMI (see Appendix~\ref{app:mmada_b32}).
Because Visual-PMI separates image dependence from text priors rather than fixing tokenizer errors, reordering helps early blocks without lifting full-caption F1.

\begin{table}[t]
    \centering
    \caption{\textbf{Short-form VQA and full AMBER-Discriminative ($14{,}216$ Qs) on LLaDA-V-8B.} Single-object existence stays neutral; multi-object Relation rises $+6.7\%$ ($^{*}$ McNemar $p{<}10^{-5}$; Appendix~\ref{app:pvalues}).}
    \label{tab:vqa_bench}
    \small
    \setlength{\tabcolsep}{5.8pt}
    \resizebox{\columnwidth}{!}{%
    \begin{tabular}{l ccccc}
        \toprule
        \textbf{Benchmark / Config} & \textbf{$N$} & \textbf{Acc $\uparrow$} & \textbf{Prec} & \textbf{Rec} & \textbf{F1 $\uparrow$} \\
        \midrule
        \multicolumn{6}{l}{\emph{AMBER-Discriminative (All 14{,}216 Qs; Overall / Relation Acc)}} \\
        Base               & 14216 & 78.0 / 61.1 & 81.2 & \textbf{87.0} & 84.0 \\
        \rowcolor[HTML]{EEF4FF}
        \textbf{\vpo{} ($\gamma{=}0.25$)} & 14216 & \textbf{78.7}$^{*}$ / \textbf{67.8}$^{*}$ & \textbf{82.5} & 86.3 & \textbf{84.4} \\
        \rowcolor[HTML]{EEF4FF}
        \textbf{VRCD+VPO ($0.25$)} & 14216 & \textbf{78.7}$^{*}$ / 66.8$^{*}$ & 82.3 & 86.5 & 84.3 \\
        \midrule
        \multicolumn{6}{l}{\emph{HallusionBench (All Visual Qs, $L{=}64, S{=}32$)}} \\
        Base               & 951 & 61.41 & 52.7 & 83.0 & 64.5 \\
        \what{} ($\gamma{=}0.5$)    & 951 & \textbf{61.93} & \textbf{53.2} & 81.2 & 64.3 \\
        \rowcolor[HTML]{EEF4FF}
        \vpo{} ($\gamma{=}0.25$)   & 951 & 61.20 & 53.1 & \textbf{83.6} & \textbf{65.0} \\
        \rowcolor[HTML]{EEF4FF}
        \vpo{} ($\gamma{=}0.35$)   & 951 & 60.57 & 52.9 & 82.5 & 64.5 \\
        \midrule
        \multicolumn{6}{l}{\emph{POPE-adversarial (Full Split, $L{=}40, S{=}20$)}} \\
        Base               & 3000 & \textbf{85.77} & \textbf{92.7} & 77.7 & \textbf{84.6} \\
        \what{} ($\gamma{=}0.5$)    & 3000 & 85.40 & 90.6 & 79.1 & 84.5 \\
        \rowcolor[HTML]{EEF4FF}
        \vpo{} ($\gamma{=}0.25$)   & 3000 & 84.70 & 88.3 & \textbf{80.3} & 84.1 \\
        \midrule
        \multicolumn{6}{l}{\emph{MMStar ($L{=}64, S{=}32$)}} \\
        Base / \what{} / \vpo{}$_{0.25}$ / \vpo{}$_{0.35}$ & 250 & \multicolumn{4}{c}{53.2 / 52.0 / 51.6 / 52.0\%} \\
        \bottomrule
    \end{tabular}}
\end{table}

\paragraph{VQA \vs{}\hspace{0.4em}relational verification.}
In single-object VQA (Table~\ref{tab:vqa_bench}), named targets and short answers leave little room for priority divergence; \vpo{} stays neutral across MMStar, POPE, HallusionBench, and AMBER-Existence while lifting HallusionBench and POPE recall.
On multi-object AMBER-Discriminative (Appendix~\ref{app:hallusion}), however, \vpo{} and VRCD+VPO achieve large gains on \textbf{Relation} (up to $+6.7\%$, $p{<}10^{-22}$) alongside \textbf{State} and overall accuracy, confirming that order helps when multi-object visual grounding is taxed.

\section{Conclusion}
\label{sec:conclusion}

Confidence-ordered unmasking in dMLLMs intuitively promises to anchor visual facts first.
Across three dMLLMs, however, we identify a \emph{Confidence Trap}: local confidence conflates linguistic predictability with image support, with late hallucinations reaching $15\times$--$23\times$ early levels as Visual-PMI decays.
These patterns fit a role for linguistic context in late errors without proving a self-reinforcing chain; order probing directly confirms that unmasking priority shapes visual grounding.

This mismatch motivates a simpler paradigm.
At $0\%$ token flips, \textbf{Visual-PMI Ordering (\vpo{})} realigns \emph{only} priority via drop-image contrast: it commits matched true objects earlier, improves captioning and relational grounding, and composes with VRCD for below-Base perplexity and top judge scores, though gains vary across benchmarks.
Together with negative controls across caching, discrete-VQ encoders, and single-object VQA, our findings invite rethinking \emph{when} \vs{} \emph{what} to decode.

\clearpage
\section*{Limitations}
\label{sec:limitations}

Our experiments explicitly characterize three boundaries of Visual-PMI Ordering (\vpo{}):
\begin{enumerate}[leftmargin=*,itemsep=2pt,topsep=2pt]
    \item \textbf{Visual encoder fidelity:} On discrete-VQ MMaDA-8B-MixCoT ($w_{\text{clip\_vit}}{=}\text{False}$), Visual-PMI prioritizes image-supported tokens but cannot fix perceptual misidentifications that themselves carry positive Visual-PMI scores.
    \item \textbf{Regime specificity:} Gains concentrate in open-ended captioning (CHAIR, AMBER-Gen) under prefix KV caching (LLaDA-V Fast-dLLM) or high baseline hallucination (Dream-VL exact), and relational verification (AMBER-Relation), while exact uncached LLaDA-V on CHAIR-500 and single-object VQA (POPE, AMBER-Existence, HallusionBench, MMStar) remain largely neutral under pure reordering.
    \item \textbf{Auxiliary forward pass and hyperparameter:} Computing $\vpmi$ adds one text-only null forward pass per step ($\sim 6.1\%$ uncached FLOPs; $+8.3\%$ exact wall-clock, and $+34\%$--$67\%$ under Fast-dLLM: $3.5 \to 4.7\text{ s/im}$ on CHAIR, $1.2 \to 2.0\text{ s/im}$ on AMBER) and one scalar weight $\gamma$ ($\gamma \in [0.20, 0.35]$, with fixed $\gamma{=}0.25$ consistently optimal for VRCD+VPO).
\end{enumerate}

\section*{Ethical Considerations}
All evaluations use publicly released checkpoints and standard open-access benchmarks (MSCOCO, AMBER, HallusionBench, POPE, MMStar) with no private or personally identifiable data. While reducing object hallucination improves factuality, decoding-time interventions cannot eliminate perceptual errors and require human oversight in safety-critical real-world applications.

\section*{Acknowledgments}
We acknowledge the use of AI tools such as GPT-6.2 and Gemini 4 for grammar checking, paraphrasing, and polishing the manuscript to improve clarity, as well as for assistance in writing and debugging portions of the associated code.

\bibliography{custom}

\clearpage
\appendix
\raggedbottom
\setcounter{dbltopnumber}{3}
\renewcommand{\dbltopfraction}{0.85}
\setlength{\dblfloatsep}{8pt plus 2pt minus 2pt}

\section{Experimental and Implementation Details}
\label{app:details}

\paragraph{Models and decoding protocols.}
All experiments were executed on a single NVIDIA RTX~4090 (24\,GB VRAM) using PyTorch~2.7.1 and Transformers~4.49.0:
\begin{itemize}[leftmargin=*,itemsep=2pt,topsep=2pt]
    \item \textbf{LLaDA-V-8B} (\texttt{GSAI-ML/LLaDA-V}): SigLIP2-SO400M vision encoder + LLaDA-8B backbone. Caption prompt: ``\textit{Describe this image in detail.}'' Default Fast-dLLM prefix KV cache refreshes every 32~steps; exact uncached runs disable prefix KV caching across all decoding steps.
    \item \textbf{Dream-VL-7B} (\texttt{Dream-org/Dream-VL-7B}): Qwen2-ViT encoder + Dream-7B shifted-logit diffusion backbone, evaluated exact uncached with LLaDA-V-matched masking.
    \item \textbf{MMaDA-8B-MixCoT} (\texttt{Gen-Verse/MMaDA-8B-MixCoT}): MAGVIT-v2 discrete VQ tokenizer encoding $512{\times}512$ images into $1{,}024$ codes (codebook size $8{,}192$, $w_{\text{clip\_vit}}{=}\text{False}$), evaluated 100\% exact uncached under both global $B{=}128$ (matched to LLaDA-V/Dream-VL) and official semi-AR $B{=}32$ with natural EOS (\texttt{<|eot|>}, token ID $126081$).
\end{itemize}

\paragraph{Canonical CHAIR and AMBER-Generative evaluation.}
We use MSCOCO~\citep{lin2014coco} val2014 ground-truth segmentation annotations ($40{,}504$ images) and the official synonym list with active NLTK WordNet~\citep{miller1995wordnet} lemmatization over a fixed seeded sample of $500$ images (seed~$42$), where CHAIR-200 coincides exactly with the first $200$ indices of CHAIR-500, and measure lexical diversity via Distinct-2~\citep{li2016diversity}.
For AMBER-Generative ($N{=}1{,}004$, prompt ``\textit{Describe this image.}'', $L{=}64, S{=}32, B{=}64$, matching VIGOR's official LLaDA-V defaults), we evaluate all 13 configurations (11 Fast-dLLM + 2 exact uncached) using the official AMBER evaluator (spaCy \texttt{en\_core\_web\_lg} + NLTK WordNet) and report CHAIR, Cover, Hal, Cog, F1, and $10{,}000$-resample paired bootstrap $p$-values.

\paragraph{Faithful baseline reproductions.}
For all attention-based dMLLM baselines (AAR~\citep{cha2026aar}, VISAGE~\citep{narnaware2026visage}, VIG-Sampler~\citep{lee2026vigsampler}, and VRCD~\citep{yuan2026vrcd}), we install a lightweight forward wrapper exclusively on the final transformer self-attention layer to extract exact post-softmax attention weights from masked response queries to visual keys while keeping SDPA and Fast-dLLM caching active across all layers.
AAR follows Algorithm~1 and Appendix~A.1 of~\citet{cha2026aar} ($n{=}16$ top heads, $m{=}4$ top visual tokens);
VISAGE follows Algorithm~1 and Section~5 of~\citet{narnaware2026visage} ($\alpha{=}0.5, \beta{=}0.25, \delta{=}10^{-6}$);
VIG-Sampler follows Algorithm~1 and Appendix~B of~\citet{lee2026vigsampler} ($\gamma{=}1.0, \lambda{=}3.0$);
VRCD reuses its official redundancy-scoring functions ($\alpha{=}1.5, \lambda{=}2.0$);
StepRefine uses its official entropy-spike detector and soft-embedding refinement routine with default settings ($W{=}16, k{=}1.5, \text{top-}p{=}0.3, \epsilon_{\text{KL}}{=}0.01$, triggering $2$--$3$ spike refinement events per caption);
and VIGOR follows its official LLaDA-V configuration, replacing visual embeddings with \mask{} embeddings under a matched Fast-dLLM prefix cache and ranking by~\citet{chen2026vigor}'s Eq.~7 ($s_i = (c_{\text{img}} - c_{\text{noimg}}) + \log\frac{\max(c_{\text{img}},\varepsilon)}{\max(c_{\text{noimg}},\varepsilon)}$, $\varepsilon{=}10^{-8}$).

\subsection{Statistical Significance Tests}
\label{app:pvalues}

All main-paper significance markers ($^{*}$) correspond to two-sided tests at $\alpha{=}0.05$: $10{,}000$-resample paired bootstrap~\citep{efron1993bootstrap} for continuous corpus metrics (F1, $\mathrm{CHAIR}_I$, Cover, and Judge scores), exact McNemar tests~\citep{mcnemar1947sampling} for paired binary outcomes ($\mathrm{CHAIR}_S$ and AMBER-Disc), Mann--Whitney $U$ tests comparing score distributions of grounded \vs{} hallucinated mentions, paired Wilcoxon signed-rank tests for matched-object unmasking shifts within each image, and Spearman rank correlation for inter-judge agreement.
Table~\ref{tab:app_pvalues} consolidates every exact $p$-value referenced across Sections~\ref{sec:confidence_trap} and~\ref{sec:experiments}.

\begin{table*}[t]
    \centering
    \caption{\textbf{Complete statistical significance summary for Sections~\ref{sec:confidence_trap} and~\ref{sec:experiments}.} Two-sided tests across $10{,}000$-resample paired bootstrap (Boot), $3{,}000$-resample image-clustered paired bootstrap (C-Boot), exact McNemar (McN), Mann--Whitney $U$ (MWU), Wilcoxon signed-rank (Wilc), and Spearman rank correlation (Spear).}
    \label{tab:app_pvalues}
    \small
    \setlength{\tabcolsep}{4.5pt}
    \resizebox{\linewidth}{!}{%
    \begin{tabular}{l l l c l}
        \toprule
        \textbf{Benchmark / Analysis} & \textbf{Comparison} & \textbf{Metric / Effect} & \textbf{Test} & \textbf{Exact $p$-Value} \\
        \midrule
        \multicolumn{5}{l}{\emph{Section~\ref{sec:confidence_trap}: Visual-PMI Scissors Effect and Order Probing (CHAIR-200)}} \\
        LLaDA-V / Dream-VL / MMaDA & Hallucination \vs{} TP ($\rho$) & AUROC $0.740$ / $0.784$ / $0.836$ & MWU & $5.9{\times}10^{-11}$ / $6.5{\times}10^{-19}$ / $1.5{\times}10^{-54}$ \\
        All 3 architectures ($B{=}128$; MMaDA $B{=}32$) & Hallucination \vs{} TP ($-\vpmi$) & AUROC $0.688$--$0.708$ ($0.658$) & MWU & $\le 1.5{\times}10^{-9}$ ($3.5{\times}10^{-9}$) \\
        All 3 architectures ($B{=}128$) & AUROC diff ($-\vpmi$ / $\rho$ \vs{} $-\log p$) & $+0.086$--$0.097$ / $+0.128$--$0.239$ & C-Boot & $\le 0.050$ / $\le 0.002$ \\
        LLaDA-V / MMaDA ($B{=}128$ / $B{=}32$) & Random / \anti{} \vs{} Base & F1 $67.49$; $-6.1$ / $-2.8$ & Boot & $0.023$; $<10^{-4}$ / $0.027$ \\
        \midrule
        \multicolumn{5}{l}{\emph{Section~\ref{subsec:main_results}: Open-Ended Captioning (LLaDA-V-8B, Dream-VL-7B) and Matched-GT Unmasking Shift}} \\
        LLaDA-V CHAIR-500 (Table~\ref{tab:main_chair500}) & \vpo{} ($0.35$) / VRCD+VPO \vs{} Base & F1 $71.59$ / $71.34$ \vs{} $69.73$ & Boot & $0.0256$ / $0.0442$ \\
        LLaDA-V CHAIR-500 (Table~\ref{tab:main_chair500}) & \vpo{} ($0.35$) \vs{} 4 attn/ref.\ peers & F1 $71.59$ \vs{} $68.17$--$69.60$ & Boot & $0.0002$--$0.0138$ \\
        LLaDA-V CHAIR-500 (Table~\ref{tab:main_chair500}) & VIGOR \vs{} Base; Exact \vpo{} \vs{} Base & F1 $70.41$; Exact $70.80$ \vs{} $71.27$ & Boot & $0.4226$; $0.93$ (n.s.) \\
        LLaDA-V AMBER-Gen (Table~\ref{tab:main_chair500}) & \vpo{} ($0.35$) / VRCD+VPO \vs{} Base & Cov $+2.3/{+}2.4$; F1 $+2.32/{+}2.40$ & Boot & $\le 0.0002$ (both) \\
        LLaDA-V AMBER-Gen (Table~\ref{tab:main_chair500}) & \vpo{} ($0.35$) raw CH \vs{} Base / Exact & CH $4.5$ \vs{} $3.9$ / $4.4$ & Boot & $0.118$ / $0.883$ (n.s.) \\
        LLaDA-V AMBER-Gen (Section~\ref{subsec:pareto}) & VRCD+VPO \vs{} VRCD & Cov $37.6$ \vs{} $35.0$ & Boot & $<10^{-4}$ \\
        LLaDA-V CHAIR-200 (Figure~\ref{fig:gamma_causal}) & \vpo{} ($0.25/0.35$) \vs{} Base & CS $-8.0$; CI $-3.95$ & McN/Boot & $0.037$ / $0.019$ \\
        Dream-VL CHAIR-200 (Table~\ref{tab:cross_arch}) & \vpo{} ($0.25$) \vs{} Base & CS $-9.0$; CI $-3.29$; F1 $71.68$ & McN/Boot & $0.0175$ / $0.0394$ / $0.0314$ \\
        Dream-VL CHAIR-200 (Table~\ref{tab:cross_arch}) & \vpo{} \vs{} VIGOR; VRCD+VPO \vs{} Base & F1 $71.68$ \vs{} $71.71$; F1 $73.42$ & Boot & $0.994$ (tie); $<10^{-4}$ \\
        Dream-VL AMBER-Gen (Table~\ref{tab:app_dream_amber}) & \vpo{} ($0.25$) \vs{} Base & Cov $+1.3$; F1 $+1.28$ & Boot & $0.0136$ / $0.0124$ \\
        Matched GT objects (LLaDA-V / Dream-VL) & \vpo{} \vs{} Base ($n{=}373 / 380$) & $\bar{\rho}$ $0.307$ \vs{} $0.389$ / $0.282$ \vs{} $0.308$ & Wilc & $5.7{\times}10^{-15}$ / $6.3{\times}10^{-6}$ \\
        \midrule
        \multicolumn{5}{l}{\emph{Sections~\ref{subsec:sensitivity}--\ref{subsec:boundaries}: Step/Stride Ablations, Dual VLM Judges, and Full AMBER-Discriminative}} \\
        Steps $S{=}128$ / Stride-2 (Table~\ref{tab:app_step_stride}) & \vpo{} \vs{} Base; Stride-2 \vs{} fresh \vpo{} & F1 $+2.70$; F1 $-2.87$ & Boot & $0.017$; $0.019$ (CI $0.022$) \\
        Dual VLM Judges (Table~\ref{tab:app_fluency_judge}) & Inter-judge; VIGOR \vs{} Base & Spearman $\rho{=}0.387$; Judge axes & Spear/Boot & $<10^{-25}$; $0.38$--$0.95$ (n.s.) \\
        Dual VLM Judges (Table~\ref{tab:app_fluency_judge}) & \vpo{} Fluency; VRCD+VPO all axes & Qwen3 Flu; both judges & Boot & $0.022$--$0.035$; $<10^{-4}$--$0.037$ \\
        AMBER-Disc ($N{=}14{,}216$, Table~\ref{tab:app_amber_disc}) & \vpo{} \vs{} Base (Overall / Rel / State) & W/L $233/128$; $126/14$; State & McN & $3.6{\times}10^{-8}$ / $1.1{\times}10^{-23}$ / $0.0062$ \\
        AMBER-Disc ($N{=}14{,}216$, Table~\ref{tab:app_amber_disc}) & VRCD+VPO \vs{} Base (Overall / Rel / State) & W/L $284/185$; $111/16$; State & McN & $5.6{\times}10^{-6}$ / $1.1{\times}10^{-18}$ / $0.0015$ \\
        \bottomrule
    \end{tabular}}
\end{table*}

\section{Mechanism Analysis and Ablation Studies}
\label{app:mechanism}

\subsection{Conditional Visual-PMI Analysis}
\label{app:cond_delta}

To test whether Visual-PMI carries discriminative information beyond both local confidence $\log p$ and unmasking progress $\rho$, Table~\ref{tab:app_cond_delta} analyzes the saved CHAIR-200 Base decoding traces per model without pooling across splits.
Matching Figure~\ref{fig:scissors}, each image's object mentions are deduplicated by canonical CHAIR node and aligned to their first subword token (mean pooling across multi-token spans yields the same qualitative trends).
All out-of-sample evaluations use image-grouped 5-fold cross-validation, and all uncertainty intervals resample by image ($3{,}000$ cluster-bootstrap draws).
Across all three models, higher $\vpmi$ retains a consistent negative conditional slope under both linear and quadratic controls ($\beta_\vpmi \in [-0.32, -0.27]$ per nat, LRT $p \le 1.9{\times}10^{-4}$), and low-$\vpmi$ mentions show higher error rates in 17 of 18 Stage $\times$ Confidence strata (1 tie, 0 reversed); out-of-sample $\Delta$AUROC is positive across all specifications, reaching significance on MMaDA across all controls and on all three models under spline controls, while linear and quadratic 95\% CIs cross zero on LLaDA-V-8B and Dream-VL-7B.

\begin{table*}[t]
    \centering
    \caption{\textbf{Conditional Visual-PMI ($\vpmi$) analysis controlling for local confidence ($\log p$) and unmasking progress ($\rho$) on CHAIR-200 Base traces.} \emph{Top}: image-clustered paired AUROC differences ($-\vpmi$ \vs{} $-\log p$), continuous conditional logistic regression ($\beta_\vpmi$ per nat, likelihood-ratio $p$ under linear and degree-2 polynomial controls), and image-grouped 5-fold CV OOF $\Delta$AUROC ($^{*}$ 95\% cluster-bootstrap CI excludes zero). \emph{Bottom}: pre-specified Stage ($\rho$ thirds) $\times$ Confidence ($p{\ge}0.5$ \vs{} $p{<}0.5$) FP\% split at each stratum's median $\vpmi$, reporting $(n / n_{\text{img}})$, Low-$\vpmi$ \vs{} High-$\vpmi$ FP\%, and difference in pp [95\% cluster-bootstrap CI].}
    \label{tab:app_cond_delta}
    \small
    \setlength{\tabcolsep}{3.6pt}
    \resizebox{\linewidth}{!}{%
    \begin{tabular}{l c c c c ccc}
        \toprule
        \multicolumn{8}{l}{\emph{Panel A: Paired AUROC Difference and Continuous Conditional Models Controlling for $(\log p, \rho)$}} \\
        \textbf{Model} & \textbf{Ment./FP/Img} & \textbf{$\Delta$AUROC ($-\vpmi$ vs. $-\log p$)} & \textbf{$\beta_\vpmi$ [95\% CI] (OR)} & \textbf{LRT $p$ (Lin / Poly2)} & \textbf{OOF $\Delta$AUC (Lin)} & \textbf{OOF $\Delta$AUC (Poly2)} & \textbf{OOF $\Delta$AUC (Spline)} \\
        \midrule
        LLaDA-V-8B          & 495 / 73 / 198  & $+0.097^{*}$ ($p{=}0.035$) & $-0.318^{*}$ [$-0.59, -0.15$] (0.73) & $1.0{\times}10^{-4}$ / $1.9{\times}10^{-4}$ & $+0.018$ [$-.015, +.051$] & $+0.020$ [$-.011, +.052$] & $+0.037^{*}$ [$+.009, +.066$] \\
        Dream-VL-7B         & 522 / 101 / 196 & $+0.086^{*}$ ($p{=}0.050$) & $-0.270^{*}$ [$-0.46, -0.15$] (0.76) & $2.2{\times}10^{-5}$ / $9.1{\times}10^{-5}$ & $+0.018$ [$-.008, +.043$] & $+0.019$ [$-.006, +.042$] & $+0.023^{*}$ [$+.000, +.045$] \\
        MMaDA ($B{=}128$)   & 771 / 282 / 198 & $+0.091^{*}$ ($p{=}0.0007$) & $-0.290^{*}$ [$-0.41, -0.18$] (0.75) & $8.8{\times}10^{-7}$ / $2.9{\times}10^{-5}$ & $+0.011^{*}$ [$+.002, +.020$] & $+0.010^{*}$ [$+.002, +.020$] & $+0.011^{*}$ [$+.002, +.021$] \\
        MMaDA ($B{=}32$)    & 617 / 155 / 198 & $+0.057$ ($p{=}0.188$)     & $-0.212^{*}$ [$-0.35, -0.09$] (0.81) & $3.8{\times}10^{-4}$ / $1.8{\times}10^{-3}$ & $+0.004$ [$-.009, +.017$] & $+0.004$ [$-.008, +.017$] & $+0.010$ [$-.002, +.022$] \\
        \midrule
        \multicolumn{8}{l}{\emph{Panel B: Stratified FP\% by Stage ($\rho$ Thirds) $\times$ Confidence ($p{\ge}0.5$ \vs{} $p{<}0.5$), Low-$\vpmi$ \vs{} High-$\vpmi$ (Median Split)}} \\
        & & \multicolumn{2}{c}{\textbf{LLaDA-V-8B} ($n / n_{\text{img}}$)} & \multicolumn{2}{c}{\textbf{Dream-VL-7B} ($n / n_{\text{img}}$)} & \multicolumn{2}{c}{\textbf{MMaDA-8B $B{=}128$} ($n / n_{\text{img}}$)} \\
        \cmidrule(lr){3-4} \cmidrule(lr){5-6} \cmidrule(lr){7-8}
        \textbf{Stage ($\rho$)} & \textbf{Conf.} & \textbf{Low / High FP\%} & \textbf{Diff pp [95\% CI]} & \textbf{Low / High FP\%} & \textbf{Diff pp [95\% CI]} & \textbf{Low / High FP\%} & \textbf{Diff pp [95\% CI]} \\
        \midrule
        Early ($<1/3$)      & $p{\ge}0.5$ & 3.9 / 2.0 (102/84)  & $+2.0$ [$-4.4, +9.6$]   & 10.1 / 3.8 (158/123) & $+6.3$ [$-1.6, +14.3$]  & 6.8 / 3.9 (205/135)  & $+2.9$ [$-3.2, +9.1$]   \\
        Early ($<1/3$)      & $p{<}0.5$   & 8.1 / 4.9 (123/108) & $+3.1$ [$-5.4, +12.1$]  & 12.9 / 4.9 (123/102) & $+8.0$ [$-1.7, +18.0$]  & 18.2 / 3.1 (131/105) & $+15.1^{*}$ [$+6.5, +24.5$] \\
        Mid $[1/3, 2/3)$    & $p{\ge}0.5$ & 14.3 / 14.3 (56/53) & $+0.0$ [$-18.2, +17.9$] & 26.3 / 13.2 (76/64)  & $+13.2$ [$-3.7, +30.1$] & 47.2 / 39.6 (106/77) & $+7.5$ [$-10.0, +25.1$] \\
        Mid $[1/3, 2/3)$    & $p{<}0.5$   & 31.2 / 12.5 (64/49) & $+18.8$ [$-1.7, +39.3$] & 34.8 / 21.7 (46/38)  & $+13.0$ [$-10.7, +39.4$]& 64.2 / 40.4 (105/73) & $+23.8^{*}$ [$+6.0, +40.7$] \\
        Late ($\ge 2/3$)    & $p{\ge}0.5$ & 25.0 / 18.5 (55/46) & $+6.5$ [$-14.3, +27.4$] & 50.0 / 6.9 (59/52)   & $+43.1^{*}$ [$+23.2, +62.1$] & 69.6 / 60.0 (111/78) & $+9.6$ [$-7.8, +26.7$] \\
        Late ($\ge 2/3$)    & $p{<}0.5$   & 43.8 / 14.9 (95/61) & $+28.9^{*}$ [$+13.3, +44.6$] & 60.0 / 53.3 (60/48) & $+6.7$ [$-19.1, +32.0$] & 77.2 / 71.4 (113/79) & $+5.8$ [$-11.2, +21.8$] \\
        \bottomrule
    \end{tabular}}
\end{table*}

\subsection{Unmasking-Order Probing}
\label{app:order}

Table~\ref{tab:app_ablation_2x2} (top) compares four unmasking schedules on CHAIR-200 while holding LLaDA-V-8B's greedy token predictions fixed ($0\%$ flips).
Breaking confidence order via uniform random unmasking lowers $\mathrm{CHAIR}_I$ relative to Base, but sacrifices substantial object recall, placing its Object F1 strictly between \anti{} and Base.
Only \vpo{} improves precision and recall simultaneously, confirming that unmasking order directly shapes the precision--recall balance during generation.

\subsection{Ablation of the Scoring Rule and Null Branch}
\label{app:ablation}

The $2{\times}2$ ablation in Table~\ref{tab:app_ablation_2x2} (bottom) strictly toggles only two orthogonal choices: the scoring rule (\citet{chen2026vigor}'s pure-gain Eq.~7 \vs{} \vpo{}'s $\log p{+}0.35\vpmi$) and the null branch (visual masking under matched Fast-dLLM prefix caching \vs{} visual-token dropping).
Cell differences represent descriptive point estimates: anchoring $\log p$ prevents repetition growth and mitigates pure-gain perplexity inflation (though standalone \vpo{} stays above Base), while dropping visual tokens further lifts Object F1 at lower latency (with slightly higher corpus perplexity under pure gain).

\begin{table*}[t]
    \centering
    \caption{\textbf{Unmasking-order probing and orthogonal $2{\times}2$ \vpo{} \vs{} VIGOR ablation (LLaDA-V-8B, CHAIR-200, $0\%$ flips).} Pure Gain uses~\citet{chen2026vigor}'s Eq.~7 under both null branches; omitting $\log p$ hurts Recall, raises Rep\%, and inflates Mistral-7B PPL, while visual masking further lowers F1 ($^{*}$ $p{<}0.05$ \vs{} Base, 10k paired bootstrap).}
    \label{tab:app_ablation_2x2}
    \small
    \setlength{\tabcolsep}{7.5pt}
    \begin{tabular}{l cccccccc}
        \toprule
        \textbf{Order / Factorization} & \textbf{CS $\downarrow$} & \textbf{CI $\downarrow$} & \textbf{Rec $\uparrow$} & \textbf{F1 $\uparrow$} & \textbf{Rep\% $\downarrow$} & \textbf{D2\% $\uparrow$} & \textbf{PPL $\downarrow$} & \textbf{s/im} \\
        \midrule
        \multicolumn{9}{l}{\emph{Unmasking-Order Probing ($0\%$ token flips)}} \\
        \anti{} ($\gamma{=}{-}0.5$) & 25.50 & 14.95 & 49.43 & 62.52$^{*}$ & 1.79 & 63.1 & 5.66 & 4.7 \\
        Random (uniform)   & 25.00 & 12.67 & 54.99 & 67.49$^{*}$ & \textbf{0.63} & 74.4 & 6.19 & 2.6 \\
        Base ($\gamma{=}0$) & 30.00 & 14.75 & 60.11 & 70.51 & 1.26 & 78.9 & 6.87 & 4.7 \\
        \rowcolor[HTML]{EEF4FF}
        \textbf{\vpo{} ($\gamma{=}0.35$)} & \textbf{22.50} & \textbf{10.97}$^{*}$ & \textbf{61.25} & \textbf{72.57} & 1.22 & 82.9 & 7.47 & 4.7 \\
        \midrule
        \multicolumn{9}{l}{\emph{Orthogonal $2{\times}2$ Ablation: Null Branch $\times$ Scoring Rule}} \\
        \rowcolor[HTML]{EEF4FF}
        \textbf{drop + \vpo{} ($\log p{+}0.35\vpmi$)} & \textbf{22.50} & \textbf{10.97} & \textbf{61.25} & \textbf{72.57} & 1.22 & 82.9 & \textbf{7.47} & \textbf{4.7} \\
        drop + Pure Gain (VIGOR Eq.~7) & 26.00 & 12.11 & 59.97 & 71.29 & 1.49 & 84.9 & 9.41 & 4.8 \\
        mask + \vpo{} ($\log p{+}0.35\vpmi$) & 26.00 & 12.94 & 60.40 & 71.32 & \textbf{1.21} & 83.2 & 7.71 & 5.2 \\
        mask + Pure Gain (VIGOR Eq.~7) & 23.00 & 12.07 & 58.12 & 69.98 & 2.04 & \textbf{85.1} & 9.05 & 5.4 \\
        \bottomrule
    \end{tabular}
\end{table*}

\subsection{Sensitivity to Denoising Steps and Score Reuse}
\label{app:steps}

Table~\ref{tab:app_step_stride} evaluates sensitivity to denoising step budgets $S \in \{32, 64, 128\}$ ($k_t \in \{4, 2, 1\}$ tokens per step) and step-strided $\vpmi$ reuse (Stride-2).
\vpo{}'s gains persist at coarser budgets and strengthen under single-token unmasking ($S{=}128$), where parallel-step collisions vanish, whereas reusing stale $\vpmi$ scores every other step degrades grounding (complete exact $p$-values appear in Table~\ref{tab:app_pvalues}).

\begin{table*}[t]
    \centering
    \caption{\textbf{Denoising-step sensitivity ($S \in \{32, 64, 128\}$) and Stride-2 $\vpmi$ reuse (LLaDA-V-8B, CHAIR-200).} \vpo{} gains strengthen at $S{=}128$ ($k_t{=}1$, $0.00\%$ Rep; $^{*}$ $p{<}0.05$ \vs{} matched-step Base), while reusing stale $\vpmi$ every 2 steps drops F1 ($^{\dagger}$ $p{<}0.05$ \vs{} fresh \vpo{}; exact $p$-values in Table~\ref{tab:app_pvalues}).}
    \label{tab:app_step_stride}
    \small
    \setlength{\tabcolsep}{8.0pt}
    \begin{tabular}{l cccccccc}
        \toprule
        \textbf{Steps / Config ($L{=}128$)} & \textbf{$k_t$} & \textbf{CS $\downarrow$} & \textbf{CI $\downarrow$} & \textbf{Rec $\uparrow$} & \textbf{F1 $\uparrow$} & \textbf{Rep\% $\downarrow$} & \textbf{D2\% $\uparrow$} & \textbf{s/im} \\
        \midrule
        $S{=}32$ Base             & 4 & 25.00 & 13.51 & 54.70 & 67.02 & 5.48 & 73.0 & 1.3 \\
        \rowcolor[HTML]{EEF4FF}
        $S{=}32$ \vpo{} ($0.35$)           & 4 & 27.00 & 13.39 & 55.27 & 67.48 & 8.85 & 75.2 & 2.3 \\
        \midrule
        $S{=}64$ Base             & 2 & 30.00 & 14.75 & 60.11 & 70.51 & 1.26 & 78.9 & 4.7 \\
        \rowcolor[HTML]{EEF4FF}
        $S{=}64$ \textbf{\vpo{} ($0.35$)}  & 2 & \textbf{22.50} & \textbf{10.97}$^{*}$ & 61.25 & \textbf{72.57} & 1.22 & 82.9 & 4.7 \\
        $S{=}64$ Stride-2 \vpo{}  & 2 & 28.50 & 14.49 & 58.83 & 69.70$^{\dagger}$ & 1.09 & 82.7 & 3.6 \\
        \midrule
        $S{=}128$ Base            & 1 & 28.50 & 14.96 & 59.12 & 69.75 & \textbf{0.00} & 80.8 & 5.2 \\
        \rowcolor[HTML]{EEF4FF}
        $S{=}128$ \textbf{\vpo{} ($0.35$)} & 1 & 26.50 & 12.50 & \textbf{61.82} & \textbf{72.45}$^{*}$ & \textbf{0.00} & \textbf{84.4} & 9.2 \\
        \bottomrule
    \end{tabular}
\end{table*}

\subsection{Computational Efficiency}
\label{app:efficiency}

Removing visual tokens compresses the auxiliary null sequence from $\sim 3{,}821$ to $\sim 188$ tokens ($\mathbf{6.1\%}$ of uncached FLOPs on LLaDA-V-8B), keeping wall-clock overhead modest under exact bidirectional decoding ($+8.3\%$ on LLaDA-V and up to $+14\%$ on Dream-VL; per-image latencies appear in Tables~\ref{tab:main_chair500}, \ref{tab:cross_arch}, and \ref{tab:app_dream_amber}).
Under Fast-dLLM prefix caching, accelerating the primary multimodal forward pass increases the relative share of the uncached drop-image branch; even so, \vpo{} and VRCD+VPO stay $13\%$--$20\%$ faster than full-mask VIGOR on LLaDA-V, $1.5\times$--$1.7\times$ faster on Dream-VL, and $5\times$--$6\times$ faster than exact uncached Base.
Caching $\vpmi$ across alternate steps (Stride-2, Table~\ref{tab:app_step_stride}) further lowers latency at the cost of grounding quality, indicating that per-step drop-image tracking strikes a stronger efficiency--fidelity balance.

\section{Extended Experimental Results}
\label{app:extended}

\subsection{Image Captioning}
\label{app:chair200_full}

Table~\ref{tab:app_chair200} reports all 18 LLaDA-V-8B decoding configurations on CHAIR-200, highlighting two trends complementary to CHAIR-500.
First, \vpo{} generalizes across diffusion schedules: under global decoding ($B{=}128$) it achieves the strongest hallucination reduction and Object F1 without VIG-Sampler's lexical diversity drop, and under semi-AR block decoding ($B{=}32$) it continues to outperform both Base and \what{}.
Second, Visual-PMI ordering composes additively with orthogonal baselines, improving both VRCD and AAR+Conf in F1, recall, and diversity while further reducing object hallucinations at matched length.

\begin{table*}[t]
    \centering
    \caption{\textbf{Extended LLaDA-V-8B CHAIR-200 results ($N{=}200$)}, covering all 18 global ($B{=}128$) and semi-AR ($B{=}32$) decoding variants ($^{*}$ $p{<}0.05$ \vs{} Base; Table~\ref{tab:app_pvalues}).}
    \label{tab:app_chair200}
    \small
    \setlength{\tabcolsep}{10.5pt}
    \begin{tabular}{l cccccc}
        \toprule
        \textbf{Config ($N{=}200$)} & \textbf{CS $\downarrow$} & \textbf{CI $\downarrow$} & \textbf{Rec $\uparrow$} & \textbf{F1 $\uparrow$} & \textbf{Rep\% $\downarrow$} & \textbf{D2\% $\uparrow$} \\
        \midrule
        \multicolumn{7}{l}{\emph{Global Diffusion ($B{=}128$)}} \\
        Base                   & 30.00 & 14.75 & 60.11 & 70.51 & 1.26 & 78.9 \\
        \what{} ($\gamma{=}0.5$)        & 27.50 & 13.93 & 58.97 & 69.99 & 1.04 & 80.6 \\
        AAR ($n{=}16,m{=}4$)   & 31.00 & 14.61 & 59.12 & 69.87 & 0.63 & 80.0 \\
        VISAGE ($\alpha{=}0.5,\beta{=}0.25$) & 27.50 & 14.26 & 59.12 & 69.98 & 1.15 & 78.1 \\
        VIG-Sampler ($\gamma{=}1,\lambda{=}3$) & \textbf{22.00} & 12.23 & 57.26 & 69.31 & \textbf{0.20} & 72.2 \\
        StepRefine (official)  & 26.50 & 14.50 & 56.27 & 67.87 & 1.37 & 79.7 \\
        VIGOR (official)       & 23.00 & 12.07 & 58.12 & 69.98 & 2.04 & \textbf{85.1} \\
        AAR + Conf             & 28.50 & 13.87 & 58.40 & 69.60 & 1.07 & 80.0 \\
        \rowcolor[HTML]{EEF4FF}
        AAR + Conf + VPO$_{0.25}$ & 26.00 & 13.58 & 59.83 & 70.71 & 1.01 & 82.4 \\
        VRCD ($\alpha{=}1.5,\lambda{=}2.0$) & 27.00 & 13.88 & 60.97 & 71.39 & 0.27 & 79.3 \\
        \rowcolor[HTML]{EEF4FF}
        VRCD + VPO$_{0.25}$   & 26.50 & 12.68 & \textbf{61.82} & 72.39 & 0.46 & 82.8 \\
        \rowcolor[HTML]{EEF4FF}
        VRCD + VPO$_{0.35}$   & 26.00 & 13.58 & 59.83 & 70.71 & 0.40 & 83.0 \\
        \rowcolor[HTML]{EEF4FF}
        \textbf{\vpo{} ($\gamma{=}0.25$)} & \textbf{22.00}$^{*}$ & \textbf{10.80}$^{*}$ & 58.83 & 70.90 & 1.38 & 81.6 \\
        \rowcolor[HTML]{EEF4FF}
        \textbf{\vpo{} ($\gamma{=}0.35$)} & 22.50 & 10.97$^{*}$ & 61.25 & \textbf{72.57} & 1.22 & 82.9 \\
        \midrule
        \multicolumn{7}{l}{\emph{Semi-AR Block Diffusion ($B{=}32$)}} \\
        Base ($B{=}32$)        & 27.00 & 14.20 & 59.40 & 70.20 & 1.81 & 82.4 \\
        \what{} ($B{=}32, \gamma{=}0.5$) & 26.00 & 12.70 & 60.68 & 71.60 & \textbf{0.97} & \textbf{84.9} \\
        \rowcolor[HTML]{EEF4FF}
        \textbf{\vpo{} ($B{=}32, \gamma{=}0.25$)} & 24.50 & 12.04 & \textbf{61.40} & \textbf{72.32} & 1.84 & 83.8 \\
        \rowcolor[HTML]{EEF4FF}
        \textbf{\vpo{} ($B{=}32, \gamma{=}0.35$)} & \textbf{23.50} & \textbf{11.76} & 59.83 & 71.31 & 2.54 & 83.4 \\
        \bottomrule
    \end{tabular}
\end{table*}

\subsection{Cross-Architecture Evaluation}
\label{app:cross_arch}

Table~\ref{tab:app_dream_amber} reports cross-architecture full AMBER-Generative ($N{=}1{,}004$, exact uncached) on Dream-VL-7B.
Consistent with CHAIR-200 (Table~\ref{tab:cross_arch}), \vpo{} significantly lifts both object coverage and F1 over Base while trimming hallucinations and repetition (exact $p$-values in Table~\ref{tab:app_pvalues}), whereas VRCD+VPO achieves the lowest CHAIR and Hal rates at $3.8\times$ lower repetition and $1.7\times$ faster inference than full-mask VIGOR on Dream-VL.

\begin{table*}[t]
    \centering
    \caption{\textbf{Cross-architecture full AMBER-Generative on Dream-VL-7B ($N{=}1{,}004, L{=}64, S{=}32$, exact uncached).} \vpo{} significantly lifts Cover and F1 ($^{*}$ $p{<}0.05$ \vs{} Base; Table~\ref{tab:app_pvalues}) while lowering CHAIR and Rep; VRCD+VPO attains lowest CHAIR ($4.2$) and Hal ($15.3\%$) at $3.8\times$ lower Rep than VIGOR.}
    \label{tab:app_dream_amber}
    \small
    \setlength{\tabcolsep}{8.0pt}
    \begin{tabular}{l cccccccc}
        \toprule
        \textbf{Method (Dream-VL)} & \textbf{CH $\downarrow$} & \textbf{Cov $\uparrow$} & \textbf{Hal $\downarrow$} & \textbf{Cog $\downarrow$} & \textbf{F1 $\uparrow$} & \textbf{Rep\% $\downarrow$} & \textbf{D2\% $\uparrow$} & \textbf{s/im} \\
        \midrule
        Base                  & 5.0 & 40.2 & 16.6 & 0.8 & 56.49 & 0.77 & 89.2 & 4.2 \\
        VRCD                  & 4.3 & 40.4 & 15.5 & \textbf{0.5} & 56.79 & \textbf{0.27} & 89.2 & \textbf{4.1} \\
        VIGOR                 & 4.6 & \textbf{42.9}$^{*}$ & 17.2 & \textbf{0.5} & \textbf{59.18}$^{*}$ & 1.41 & \textbf{92.9} & 8.2 \\
        \rowcolor[HTML]{EEF4FF}
        \textbf{\vpo{} ($0.25$, Ours)} & 4.7 & 41.5$^{*}$ & 17.0 & 0.7 & 57.77$^{*}$ & 0.68 & 90.9 & 4.8 \\
        \rowcolor[HTML]{EEF4FF}
        \textbf{VRCD+VPO ($0.25$)} & \textbf{4.2} & 41.0 & \textbf{15.3} & 0.6 & 57.46 & 0.37 & 90.6 & 4.8 \\
        \bottomrule
    \end{tabular}
\end{table*}

\subsection{Visual Question Answering}
\label{app:hallusion}

Table~\ref{tab:app_hallusion} gives the full HallusionBench ($N{=}951$) breakdown and Table~\ref{tab:app_amber_disc} gives all seven splits of full AMBER-Discriminative ($N{=}14{,}216$; LLaDA-V-8B using $L{=}16, S{=}8$ decoding steps).

\begin{table*}[t]
    \centering
    \caption{\textbf{Full HallusionBench ($N{=}951$) sub-metric breakdown on LLaDA-V-8B.} Excluding 12 unparsed outputs, parsed accuracy for \vpo{} ($0.25$) is $61.98\%$ \vs{} $61.41\%$ Base.}
    \label{tab:app_hallusion}
    \small
    \setlength{\tabcolsep}{10.0pt}
    \begin{tabular}{l ccccccc}
        \toprule
        \textbf{Config} & \textbf{aAcc} & \textbf{fAcc} & \textbf{qAcc} & \textbf{F1} & \textbf{vi=1} & \textbf{vi=2} & \textbf{VD / VS} \\
        \midrule
        Base             & 61.41 & 31.21 & 33.63 & 64.5 & 70.92 & 52.98 & 56.35 / 69.72 \\
        \what{} ($0.5$)           & \textbf{61.93} & \textbf{32.08} & \textbf{34.07} & 64.3 & 70.25 & \textbf{54.56} & 56.18 / \textbf{71.39} \\
        \rowcolor[HTML]{EEF4FF}
        \vpo{} ($0.25$)          & 61.20 & 31.50 & 32.97 & \textbf{65.0} & \textbf{71.59} & 51.98 & \textbf{56.68} / 68.61 \\
        \rowcolor[HTML]{EEF4FF}
        \vpo{} ($0.35$)          & 60.57 & 31.50 & 32.53 & 64.5 & 70.47 & 51.79 & 56.35 / 67.50 \\
        \bottomrule
    \end{tabular}
\end{table*}

\begin{table*}[t]
    \centering
    \caption{\textbf{Full AMBER-Discriminative ($N{=}14{,}216$) breakdown on LLaDA-V-8B ($L{=}16, S{=}8$).} \vpo{} and VRCD+VPO significantly lift \textbf{Relation} ($+6.7\% / +5.7\%$), \textbf{State}, and \textbf{Overall} accuracy ($^{*}$ exact McNemar $p{<}0.01$ \vs{} Base; full W/L and $p$-values in Table~\ref{tab:app_pvalues}).}
    \label{tab:app_amber_disc}
    \small
    \setlength{\tabcolsep}{9.5pt}
    \begin{tabular}{l r cc cc cc}
        \toprule
        & & \multicolumn{2}{c}{\textbf{Base}} & \multicolumn{2}{c}{\textbf{\vpo{} ($0.25$)}} & \multicolumn{2}{c}{\textbf{VRCD+VPO}} \\
        \cmidrule(lr){3-4} \cmidrule(lr){5-6} \cmidrule(lr){7-8}
        \textbf{Split} & \textbf{$N$} & \textbf{Acc} & \textbf{F1} & \textbf{Acc} & \textbf{F1} & \textbf{Acc} & \textbf{F1} \\
        \midrule
        \textbf{Overall} & 14216 & 78.0 & 84.0 & \textbf{78.7}$^{*}$ & \textbf{84.4} & \textbf{78.7}$^{*}$ & 84.3 \\
        Existence        & 4924  & \textbf{81.6} & \textbf{89.8} & 81.2 & 89.6 & 81.4 & 89.7 \\
        Attribute (All)  & 7628  & 79.3 & \textbf{81.6} & \textbf{79.5} & 81.5 & \textbf{79.5} & \textbf{81.6} \\
        \quad State      & 4764  & 75.1 & 78.3 & 75.6$^{*}$ & 78.6 & \textbf{75.8}$^{*}$ & \textbf{78.8} \\
        \quad Number     & 2072  & \textbf{87.6} & \textbf{88.3} & 86.7 & 87.2 & 86.7 & 87.3 \\
        \quad Action     & 792   & 83.0 & 85.0 & \textbf{84.2} & \textbf{85.8} & 83.0 & 84.9 \\
        \textbf{Relation} & 1664 & 61.1 & 67.8 & \textbf{67.8}$^{*}$ & \textbf{71.6} & 66.8$^{*}$ & 71.0 \\
        \bottomrule
    \end{tabular}
\end{table*}

\section{Fluency and Generation Quality}
\label{app:quality}

\begin{table*}[t]
    \centering
    \caption{\textbf{Fluency perplexity (Mistral-7B PPL $\downarrow$ on LLaDA-V CHAIR-500 / Dream-VL CHAIR-200) and dual blind VLM-as-a-Judge (LLaDA-V CHAIR-200, $1$--$5$ $\uparrow$).} Both judges independently rank VRCD+VPO $>$ \vpo{} $>$ VIGOR $\approx$ Base ($^{*}$ $p{<}0.04$ \vs{} Base; $^{\dagger}$ $p{<}0.04$ \vs{} VIGOR; exact $p$-values in Table~\ref{tab:app_pvalues}).}
    \label{tab:app_fluency_judge}
    \small
    \setlength{\tabcolsep}{3.5pt}
    \resizebox{\linewidth}{!}{%
    \begin{tabular}{l cc c ccccc c ccccc}
        \toprule
        & \multicolumn{2}{c}{\textbf{Corpus PPL $\downarrow$}} & & \multicolumn{5}{c}{\textbf{Judge 1: Qwen2.5-VL-3B~\citep{bai2025qwen25vl} $\uparrow$}} & & \multicolumn{5}{c}{\textbf{Judge 2: Qwen3-VL-4B~\citep{bai2025qwen3vl} $\uparrow$}} \\
        \cmidrule(lr){2-3} \cmidrule(lr){5-9} \cmidrule(lr){11-15}
        \textbf{Method} & \textbf{LLaDA} & \textbf{Dream} & & \textbf{Obj} & \textbf{Attr/Rel} & \textbf{Detail} & \textbf{Fluency} & \textbf{Mean} & & \textbf{Obj} & \textbf{Attr/Rel} & \textbf{Detail} & \textbf{Fluency} & \textbf{Mean} \\
        \midrule
        Base & 6.94 & 6.24 & & 3.80 & 3.62 & 3.80 & 4.41 & 3.90 & & 2.99 & 2.70 & 2.79 & 3.62 & 3.02 \\
        VIGOR & 9.13 & 8.86 & & 3.79 & 3.65 & 3.77 & 4.47 & 3.92 & & 2.97 & 2.77 & 2.83 & 3.66 & 3.06 \\
        \rowcolor[HTML]{EEF4FF}
        \textbf{\vpo{} ($0.35 / 0.25$)} & 7.35 & 6.74 & & 3.86 & 3.70 & 3.86 & 4.49 & 3.97 & & 3.06 & 2.82 & 2.88 & 3.83$^{*\dagger}$ & 3.15 \\
        \rowcolor[HTML]{EEF4FF}
        \textbf{VRCD+VPO ($0.25$)} & \textbf{6.27} & \textbf{6.01} & & \textbf{3.94}$^{*\dagger}$ & \textbf{3.82}$^{*\dagger}$ & \textbf{3.92}$^{*\dagger}$ & \textbf{4.63}$^{*\dagger}$ & \textbf{4.08}$^{*\dagger}$ & & \textbf{3.16}$^{*\dagger}$ & \textbf{2.96}$^{*\dagger}$ & \textbf{3.01}$^{*\dagger}$ & \textbf{4.42}$^{*\dagger}$ & \textbf{3.39}$^{*\dagger}$ \\
        \bottomrule
    \end{tabular}}
\end{table*}

\begin{table*}[t]
    \centering
    \caption{\textbf{Per-block decomposition of MMaDA-8B-MixCoT ($B{=}32$, $N{=}200$).} \vpo{} improves Block-0 grounding ($+19$ TP), but high-PMI perceptual errors ($\bar{\vpmi}_{\text{FP}} > +1.8$) and late-block FP saturation bound full-caption gains.}
    \label{tab:app_mmada_blocks}
    \small
    \setlength{\tabcolsep}{12.0pt}
    \begin{tabular}{l l ccc}
        \toprule
        \textbf{Config (Stop)} & \textbf{Block} & \textbf{TP / FP} & \textbf{FP\%} & \textbf{$\bar{\vpmi}_{\text{TP}}$ / $\bar{\vpmi}_{\text{FP}}$} \\
        \midrule
        \multirow{3}{*}{Base ($82.4$)} & Blk~0 ($0\text{--}31$)  & 303 / 30 & 9.0\%  & $+2.86$ / $+1.82$ \\
                                                & Blk~1 ($32\text{--}63$) & 107 / 62 & 36.7\% & $+1.41$ / $+0.84$ \\
                                                & Blk~2 ($64\text{--}95$) & 51 / 62  & 54.9\% & $+1.69$ / $+0.90$ \\
        \midrule
        \multirow{3}{*}{\vpo{} ($0.25$, $84.3$)} & Blk~0 ($0\text{--}31$)  & \textbf{322} / 31 & \textbf{8.8\%}  & $+3.88$ / $+1.94$ \\
                                                  & Blk~1 ($32\text{--}63$) & 96 / 75  & 43.9\% & $+2.02$ / $+1.13$ \\
                                                  & Blk~2 ($64\text{--}95$) & 44 / 61  & 58.1\% & $+1.63$ / $+1.16$ \\
        \bottomrule
    \end{tabular}
\end{table*}

\begin{table*}[t]
    \centering
    \caption{\textbf{Targeted upgrade and ablation probes.} Across HallusionBench, POPE, MMaDA, and exact LLaDA-V, adding EOS exemption, positive clamping (PPMI), online early stopping, or late-stage logit rescue does not surpass Base outside \vpo{}'s target regime ($^{*}$ significant F1 recovery over \vpo{} at $p{=}0.049$, still below Base).}
    \label{tab:app_upgrades}
    \small
    \setlength{\tabcolsep}{12.0pt}
    \begin{tabular}{l l l}
        \toprule
        \textbf{Setting} & \textbf{Variant} & \textbf{Result} \\
        \midrule
        \multirow{3}{*}{HallusionBench ($N{=}150$, all 19 Unk)}
          & \vpo{} / EOS-Exempt & 62.0\% (Unk 12) \\
          & PPMI ($\max(0,\vpmi)$) & 62.0\% (Unk 10) \\
          & PPMI + LateRescue & 62.7\% (Unk 10) \\
        \midrule
        \multirow{2}{*}{POPE-adv ($N{=}300$)}
          & Base & Acc 85.0\%, F1 83.9 \\
          & \vpo{} / PPMI / LateRescue & Identical: 86.0\%, F1 85.5 \\
        \midrule
        \multirow{4}{*}{MMaDA $B{=}32$ ($N{=}100$)}
          & Base & CS 53.0, CI 25.97, F1 \textbf{70.86} \\
          & \vpo{} / EOS-Exempt & CS 56.0, CI 29.00, F1 67.53 \\
          & PPMI & CS 56.0, CI 28.57, F1 68.47 \\
          & PPMI + EOS-Stop & CS 56.0, CI 26.75, F1 69.45$^{*}$ \\
        \midrule
        \multirow{3}{*}{LLaDA-V Exact ($N{=}100$, uncached)}
          & Base Exact & CS 25.0, CI \textbf{11.38}, F1 \textbf{71.36} \\
          & \vpo{} ($0.25$ Exact) & CS \textbf{24.0}, CI 12.30, F1 70.28 \\
          & PPMI + LateRescue (2.5\% flip) & CS 28.0, CI 13.49, F1 70.67 \\
        \bottomrule
    \end{tabular}
\end{table*}

\subsection{Perplexity Evaluation}
\label{app:ppl}

Token-weighted corpus perplexity under Mistral-7B-Instruct-v0.3~\citep{jiang2023mistral} exposes a hidden syntactic cost of confidence-free counterfactual ordering (Tables~\ref{tab:main_chair500}, \ref{tab:app_ablation_2x2}, and \ref{tab:app_fluency_judge}).
Omitting local confidence $\log p$ in VIGOR inflates corpus perplexity by $+32\%$ on LLaDA-V CHAIR-500 and $+42\%$ on exact Dream-VL CHAIR-200 alongside elevated repetition.
The $2{\times}2$ factorization in Table~\ref{tab:app_ablation_2x2} isolates the scoring rule as the primary cause: pure visual gain pushes perplexity sharply upward under both null branches, whereas anchoring $\log p$ holds standalone \vpo{} close to Base while lifting lexical diversity.
Composing \vpo{} with VRCD removes residual parallel-step collisions and lowers perplexity below Base on both architectures.

\subsection{VLM-Based Evaluation and Inter-Judge Agreement}
\label{app:judges}

Beyond lexicon-based CHAIR, Table~\ref{tab:app_fluency_judge} reports blind four-axis VLM-as-a-Judge scores ($1$--$5$ scale, $N{=}200$ CHAIR-200 images) from two independent open-weight judges: Qwen2.5-VL-3B-Instruct~\citep{bai2025qwen25vl} and Qwen3-VL-4B-Instruct~\citep{bai2025qwen3vl}.
Both judges yield identical method rankings (VRCD+VPO $>$ \vpo{} $>$ VIGOR $\approx$ Base) with strong inter-judge agreement (Spearman $\rho{=}0.387, p{<}10^{-25}$; $65.1\%$ non-tie pairwise agreement on VRCD+VPO \vs{} VIGOR): VIGOR delivers no significant judge gain over Base, \vpo{} improves every axis (significantly on Qwen3-VL Fluency), and VRCD+VPO significantly outperforms both Base and VIGOR on every axis across both judges (exact $p$-values in Table~\ref{tab:app_pvalues}).
Both judges score each image--caption pair blindly under deterministic greedy decoding (input capped at $512{\times}512$) with the exact prompt template below:

\begin{tcolorbox}[
    colframe=promptblue,
    colback=promptblue!4!white,
    colbacktitle=promptblue,
    coltitle=white,
    fonttitle=\small\rmfamily,
    fontupper=\footnotesize\ttfamily\raggedright,
    title={Blind VLM-as-a-Judge Evaluation Prompt},
    arc=3pt,
    boxrule=0.8pt,
    left=5pt,
    right=5pt,
    top=4pt,
    bottom=4pt,
    toptitle=2pt,
    bottomtitle=2pt,
    before skip=4pt,
    after skip=4pt
]
You are a strict image-caption evaluator. Rate the caption below against the image on four 1-5 integer scales:\\[2pt]
- obj: Object faithfulness (5=no hallucinated objects, 1=many nonexistent objects)\\
- attr\_rel: Attribute \& spatial/action relation accuracy (5=all colors/counts/relations accurate, 1=many wrong)\\
- detail: Visual completeness and informative detail (5=rich \& thorough, 1=vague/sparse)\\
- fluency: Grammatical fluency and naturalness (5=clean prose, 1=broken grammar or word repetition)\\[2pt]
Caption: "<generated caption>"\\[2pt]
Output ONLY valid JSON with keys obj, attr\_rel, detail, fluency. Example: \{"obj":4,"attr\_rel":4,"detail":4,"fluency":5\}
\end{tcolorbox}

\section{Failure Modes and Applicability}
\label{app:limits}

\subsection{Visual Misperception in MMaDA}
\label{app:mmada_b32}

MMaDA is evaluated under both global ($B{=}128$) and official semi-AR ($B{=}32$) exact uncached decoding.
Under the semi-AR schedule ($n{=}617$ object mentions), the Scissors Effect remains strong (unmasking-step AUROC $0.812$, $p{=}2.6\times 10^{-31}$; $-\vpmi$ AUROC $0.658$, $p{=}3.5\times 10^{-9}$; FP\% rises from $6.5\%$ in $[0,0.2)$ to $67.3\%$ in $[0.6,0.8)$).
The per-block decomposition in Table~\ref{tab:app_mmada_blocks} explains why reordering does not lower full-caption CHAIR on MMaDA: \vpo{} strengthens grounding inside Block~0 where coarse VQ codes capture salient objects, yet even Block-0 false positives carry high positive Visual-PMI due to discrete-VQ visual misperception.
Once coarse visual evidence is exhausted in Blocks~1--2, slightly longer generation shifts additional mentions into a high-FP tail.

\subsection{Exact Decoding and Short-Form VQA}
\label{app:exact_vqa}

The remaining two boundaries share one cause: unmasking priority matters only when confidence and visual support diverge appreciably.
Disabling prefix KV caching on LLaDA-V lets visual keys co-adapt at every step and lowers baseline CHAIR-500 errors, leaving exact \vpo{} neutral on CHAIR-500 while still lifting exact AMBER-Gen F1 (Table~\ref{tab:main_chair500}); exact Dream-VL-7B retains higher baseline hallucination, so reordering still yields significant gains (Table~\ref{tab:cross_arch}).
Similarly, in short-form single-object VQA (Table~\ref{tab:vqa_bench}, Tables~\ref{tab:app_hallusion}--\ref{tab:app_amber_disc}), named targets leave little room for priority divergence and accuracy stays neutral, whereas multi-object AMBER-Relation restores grounding pressure and yields large, significant \vpo{} gains (Table~\ref{tab:app_pvalues}).

\subsection{Additional Decoding Variants}
\label{app:upgrades}

Table~\ref{tab:app_upgrades} summarizes four targeted probes verifying that our three regime boundaries are intrinsic rather than artifacts of negative-$\vpmi$ EOS penalization or missing late-stage decoding heuristics.

\section{Qualitative Analysis}
\label{app:qualitative}

\subsection{Verbatim Caption Comparisons}
\label{app:captions}

Table~\ref{tab:app_qualitative} shows two verbatim CHAIR-200 traces: a kitchen on LLaDA-V-8B (433504.jpg) and a workspace on Dream-VL-7B (230190.jpg), with true positives in \textcolor[HTML]{0648D7}{\textbf{blue}} (\textcolor[HTML]{16A34A}{\textbf{green}} in Figures~\ref{fig:app_token_rho}--\ref{fig:app_token_pmi}) and hallucinations in \textcolor[HTML]{C90000}{\textbf{red}}, annotated with $(\rho, \vpmi)$.
At $0\%$ token flips, Base defers visible objects and hallucinates context-plausible items, \vpo{} commits grounded objects earlier and removes false positives, VRCD+VPO further removes phrasing collisions, and \anti{} either increases hallucinations (Case~1) or collapses into repetition (Case~2).

\subsection{Token-Level Unmasking and Visual-PMI Heatmaps}
\label{app:heatmaps}

\begin{figure*}[t]
    \centering
    \includegraphics[width=0.92\linewidth]{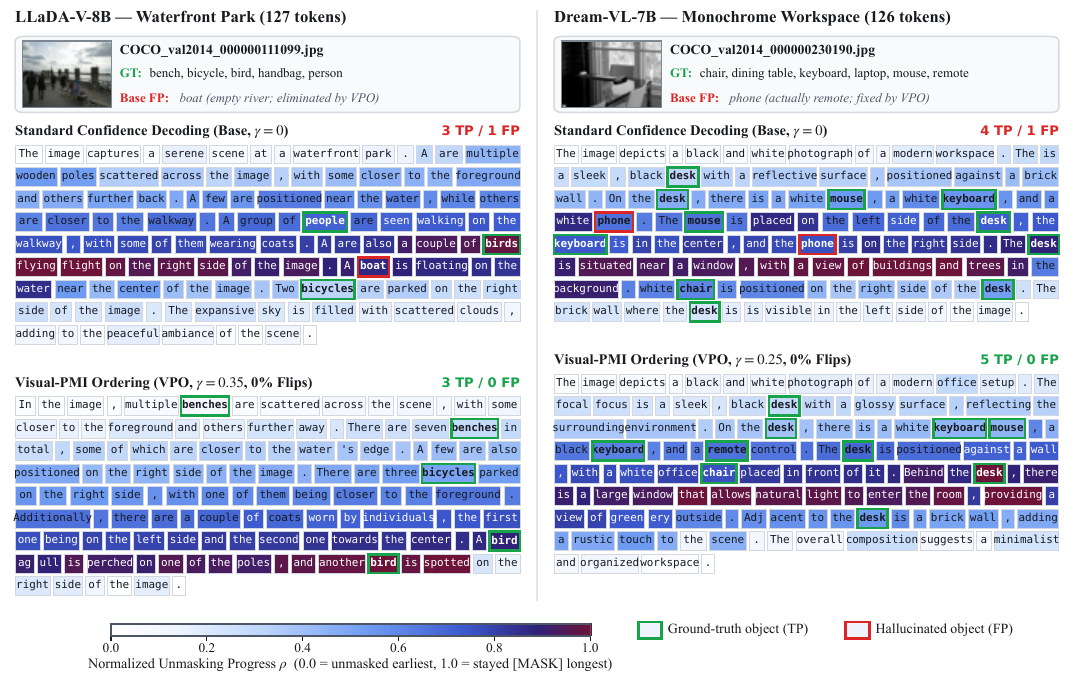}
    \caption{\textbf{Token-level unmasking progress ($\rho \in [0,1]$) heatmaps with input MSCOCO images: \emph{Left}, LLaDA-V-8B waterfront park (111099.jpg); \emph{Right}, Dream-VL-7B workspace (230190.jpg).} Lighter cells unmask earliest; darker cells stay \mask{} longest. Under Base, opening/closing boilerplate unmasks first ($\rho{<}0.25$) while late prior hallucinations (\textit{boat} $\rho{=}0.87$, \textit{phone} $0.67$, red boxes) emerge; \vpo{} ($0\%$ flips) anchors true objects early (\textit{benches} $\rho{=}0.08$, \textit{keyboard}/\textit{mouse} $0.44$, green boxes) and eliminates all false positives.}
    \label{fig:app_token_rho}
\end{figure*}

\begin{figure*}[b]
    \centering
    \includegraphics[width=0.92\linewidth]{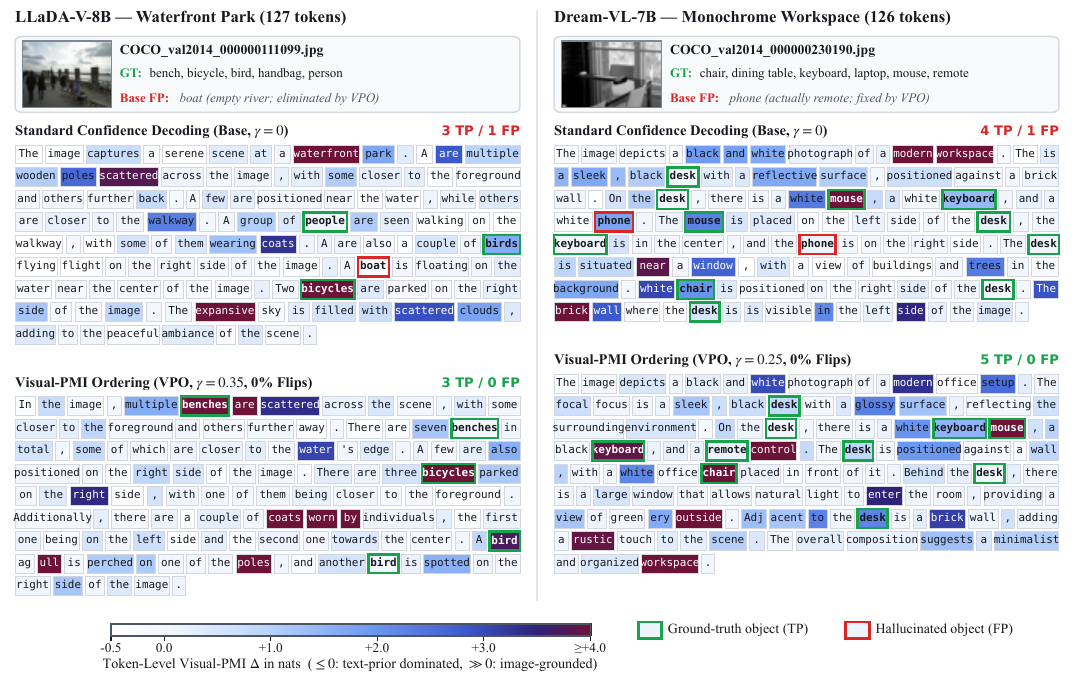}
    \caption{\textbf{Companion token-level Visual-PMI ($\vpmi$, nats) heatmaps for the exact same images and trajectories as Figure~\ref{fig:app_token_rho}.} On the left, the hallucinated \textit{boat} ($\vpmi{=}{-}0.41$, red box) sits in a pure-white text-prior cell ($\vpmi \le 0$) on empty water, whereas grounded COCO objects (\textit{benches} ${+}6.95$, \textit{bicycles} ${+}5.30$, \textit{bird} ${+}3.69$; \textit{mouse} ${+}4.79$, \textit{chair} ${+}4.92$, green boxes) glow strongly positive.}
    \label{fig:app_token_pmi}
\end{figure*}

Figures~\ref{fig:app_token_rho}--\ref{fig:app_token_pmi} pair token-level unmasking progress ($\rho \in [0,1]$) and Visual-PMI ($\vpmi$) heatmaps for LLaDA-V-8B (111099.jpg) and Dream-VL-7B (230190.jpg).
Base commits framing early while late hallucinations appear in dark, low-$\vpmi$ cells; \vpo{} commits visible objects early in bright, positive-$\vpmi$ cells without false positives.

\clearpage
\begin{table*}[p]
    \centering
    \caption{\textbf{Verbatim qualitative comparisons across Base, \vpo{}, and \anti{} ($0\%$ token flips for all three).} Each MSCOCO input image is paired with verbatim captions; ground-truth COCO true positives are highlighted in \textcolor[HTML]{0648D7}{\textbf{blue}} and hallucinations in \textcolor[HTML]{C90000}{\textbf{red}}, annotated with measured $(\rho, \vpmi)$ from the saved decoding traces.}
    \label{tab:app_qualitative}
    \small
    \setlength{\fboxsep}{0pt}
    \begin{tabular}{@{}m{0.24\linewidth} @{\hspace{8pt}} m{0.74\linewidth}@{}}
        \toprule
        \textbf{Input Image \& GT} & \textbf{Config (TP/FP) \; \& \; Verbatim Generated Caption with Measured Traces $(\rho, \vpmi)$} \\
        \midrule
        \multicolumn{2}{@{}l@{}}{\textbf{Case 1: LLaDA-V-8B} (COCO\_val2014\_000000433504.jpg)} \\
        \midrule
        \begin{minipage}[c]{\linewidth}
            \centering
            \fcolorbox{black!25}{white}{\includegraphics[width=0.98\linewidth]{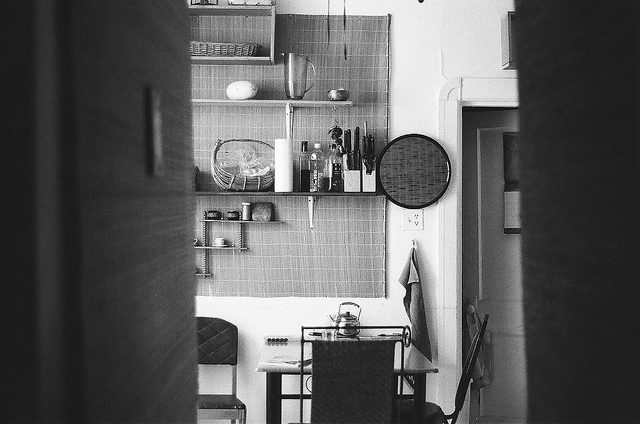}}\\[3pt]
            \scriptsize\raggedright\textbf{GT:} \textit{bottle, bowl, chair, cup, dining table, knife, scissors}
        \end{minipage} &
        \begin{tabular}{@{}p{0.18\linewidth} @{\hspace{6pt}} p{0.79\linewidth}@{}}
            Base \newline (2 TP / 2 FP) &
            ``The image showcases a well-organized kitchen with a variety of items. On the left side, there's a \textcolor[HTML]{C90000}{\textbf{stove}} \scriptsize{($\rho{=}0.43, \vpmi{=}{-}0.01$)} \small equipped with a kettle, and a kitchen appliance, possibly a \textcolor[HTML]{C90000}{\textbf{microwave}} \scriptsize{($0.65, {-}0.08$)}\small, is placed above the stove. On the countertop, there are a couple of \textcolor[HTML]{0648D7}{\textbf{bowls}} \scriptsize{($0.79, {+}0.81$)}\small\dots{} A large object, possibly a \textcolor[HTML]{0648D7}{\textbf{table}} \scriptsize{($0.98, {+}2.17$)} \small or countertop, is located towards the bottom\dots{}'' \\
            \addlinespace[4pt]
            \textbf{\vpo{} (0.35)} \newline (\textbf{3 TP / 0 FP}) &
            ``The image showcases a cozy kitchen scene. On the left side, there's a shelf filled with various items, including a basket, a \textcolor[HTML]{0648D7}{\textbf{bowl}} \scriptsize{($0.51, {+}0.78$)}\small, and a mug. Towards the center, a \textcolor[HTML]{0648D7}{\textbf{table}} \scriptsize{($0.59, {+}0.18$)} \small stretches across the width of the image, with a teapot and a coffee neatly placed on it\dots{} A \textcolor[HTML]{0648D7}{\textbf{chair}} \scriptsize{($0.65, {+}1.28$)} \small is placed at the front of the table\dots{}'' \\
            \addlinespace[4pt]
            \anti{} ($-0.5$) \newline (1 TP / 3 FP) &
            ``The image showcases a well-equipped kitchen with a \textcolor[HTML]{C90000}{\textbf{stove}} \scriptsize{($0.65, {+}0.64$)} \small situated towards the right side, a \textcolor[HTML]{C90000}{\textbf{sink}} \scriptsize{($0.73, {+}0.19$)} \small in the center, and a \textcolor[HTML]{C90000}{\textbf{refrigerator}} \scriptsize{($0.81, {-}0.27$)} \small to the left\dots{}'' \emph{(lone true \textcolor[HTML]{0648D7}{\textbf{chair}} deferred to $\rho{=}0.98, \vpmi{=}{+}2.82$)} \\
        \end{tabular} \\
        \midrule
        \multicolumn{2}{@{}l@{}}{\textbf{Case 2: Dream-VL-7B} (COCO\_val2014\_000000230190.jpg)} \\
        \midrule
        \begin{minipage}[c]{\linewidth}
            \centering
            \fcolorbox{black!25}{white}{\includegraphics[width=0.98\linewidth]{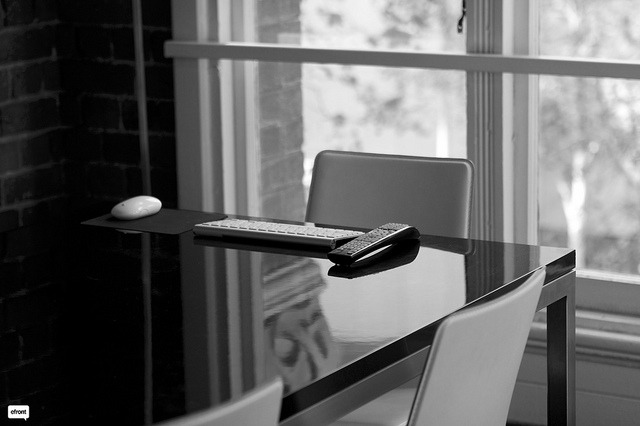}}\\[3pt]
            \scriptsize\raggedright\textbf{GT:} \textit{chair, dining table, keyboard, laptop, mouse, remote}
        \end{minipage} &
        \begin{tabular}{@{}p{0.18\linewidth} @{\hspace{6pt}} p{0.79\linewidth}@{}}
            Base \newline (4 TP / 1 FP) &
            ``The image depicts a black and white photograph of a modern workspace\dots{} a sleek, black \textcolor[HTML]{0648D7}{\textbf{desk}} \scriptsize{($\rho{=}0.30, \vpmi{=}{-}0.19$)}\small\dots{} On the desk, there is a white \textcolor[HTML]{0648D7}{\textbf{mouse}} \scriptsize{($0.54, {+}5.29$)}\small, a white \textcolor[HTML]{0648D7}{\textbf{keyboard}} \scriptsize{($0.56, {+}1.41$)}\small, and a white \textcolor[HTML]{C90000}{\textbf{phone}} \scriptsize{($0.67, {+}1.78$)}\small\dots{} white \textcolor[HTML]{0648D7}{\textbf{chair}} \scriptsize{($0.60, {+}2.06$)} \small is positioned on the right side\dots{}'' \\
            \addlinespace[4pt]
            \textbf{\vpo{} (0.25)} \newline (\textbf{5 TP / 0 FP}) &
            ``The image depicts a black and white photograph of a modern office setup\dots{} a sleek, black \textcolor[HTML]{0648D7}{\textbf{desk}} \scriptsize{($0.29, {+}0.82$)}\small\dots{} On the desk, there is a white \textcolor[HTML]{0648D7}{\textbf{keyboard}} \scriptsize{($0.44, {+}1.52$)} \small \textcolor[HTML]{0648D7}{\textbf{mouse}} \scriptsize{($0.44, {+}4.79$)}\small, a black keyboard, and a \textcolor[HTML]{0648D7}{\textbf{remote}} \scriptsize{($0.67, {+}0.18$)} \small control\dots{} a white office \textcolor[HTML]{0648D7}{\textbf{chair}} \scriptsize{($0.76, {+}4.92$)} \small placed in front of it\dots{}'' \\
            \addlinespace[4pt]
            \textbf{VRCD+VPO} \newline (\textbf{5 TP / 0 FP}) &
            ``\dots{}a sleek, black \textcolor[HTML]{0648D7}{\textbf{desk}} with a glossy finish. On the desk, there is a white computer \textcolor[HTML]{0648D7}{\textbf{mouse}}, a white \textcolor[HTML]{0648D7}{\textbf{keyboard}}, and a \textcolor[HTML]{0648D7}{\textbf{remote}} control\dots{} A white office \textcolor[HTML]{0648D7}{\textbf{chair}} is placed directly in front of the desk\dots{}'' \emph{(fixes parallel phrasing/color slip)} \\
            \addlinespace[4pt]
            \anti{} ($-0.5$) \newline (1 TP / 0 FP) &
            ``The image depicts a room scene with a wall, a \textcolor[HTML]{0648D7}{\textbf{chair}} \scriptsize{($1.00, {-}0.53$)}\small, a chair, a, a chair, a chair, and a chair\dots{} The chair is located on the left side\dots{} while the chair is positioned on the right side\dots{}'' \emph{(loses desk/mouse/keyboard/remote; severe repetition collapse)} \\
        \end{tabular} \\
        \bottomrule
    \end{tabular}
\end{table*}
\clearpage

\end{document}